\documentclass[letterpaper]{article}
\usepackage[preprint]{aaai2027}
\usepackage[hyphens]{url}
\usepackage{graphicx}
\usepackage{natbib}
\usepackage{caption}
\usepackage{booktabs}
\usepackage{array}
\usepackage{amsmath}
\usepackage{amssymb}
\newcolumntype{Q}[1]{>{\centering\arraybackslash}p{#1}}

\title{RTEF-Net: Recurrent Texture-Exposure Fusion\\for Low-Light Visible-Infrared Images}
\author{
    Linfan Yang, Yingkai Zhang, Ying Fu\thanks{Corresponding author: Ying Fu}
}
\affiliations{
    School of Computer Science and Technology,\\
    Beijing Institute of Technology\\
    \{yanglinfan, zhangyingkai, fuying\}@bit.edu.cn
}

\begin{document}

\maketitle

\begin{abstract}
Visible-infrared image fusion (VIF) combines visible appearance with infrared thermal information for reliable perception. In low-light scenes, it must exploit reliable infrared target and structural cues while correcting abnormal visible exposure. However, existing methods often couple structural fusion with exposure reconstruction within a shared feature representation, which may suppress complementary details under modality-specific luminance abnormalities and weaken infrared-target contrast during exposure correction. To address these limitations, we propose the Recurrent Texture-Exposure Fusion Network (RTEF-Net), a two-stage framework that separates structural fusion from luminance reconstruction. In Stage I, Infrared-Guided Visible Retinex Decomposition (IGVRD) uses infrared structural guidance to assist visible-image Retinex decomposition and remove degraded illumination. In Stage II, Recurrent Texture Fusion and Exposure Refinement (RTFER) integrates complementary structures through recurrent intra- and inter-modal enhancement, while refining an exposure map with exposure guidance and applying Detail-Preserving Exposure Modulation to preserve high-frequency details. This coordinated design preserves fine textures and infrared-target saliency while reconstructing spatially adaptive exposure under nonuniform illumination. Experiments on LLVIP, MSRS, and RoadScene show that RTEF-Net produces high-quality fusion results and boosts performance in downstream pedestrian detection.
\end{abstract}

\section{Introduction}
Visible-infrared image fusion (VIF) combines visible-image (VI) appearance with infrared (IR) thermal structure for reliable all-day perception \citep{ma2019survey,zhang2023vifdl,liu2025datacompat}. In low-light scenes, VI images provide fine textures but often suffer from darkness, nonuniform illumination, glare, and over-exposure, whereas IR images retain reliable thermal structures and salient targets under weak illumination \citep{jia2021llvip}. Low-light VIF therefore needs to effectively preserve complementary cross-modal structures while correcting difficult exposure conditions across spatially varying low-light regions.

Existing VIF methods have evolved from hand-crafted fusion rules to learning-based cross-modal representation learning \citep{ma2019survey,zhang2023vifdl}. Low-light approaches further incorporate illumination-aware fusion or joint enhancement-and-fusion strategies \citep{tang2022piafusion,liu2024lenfusion}. Despite this progress, many methods still model texture transfer and luminance reconstruction within a shared feature space, potentially causing interference between structural integration and exposure correction.

\begin{figure}[t]
\centering
\setlength{\tabcolsep}{0.4mm}
\begin{tabular}{@{}cccc@{}}
\includegraphics[width=0.24\columnwidth]
{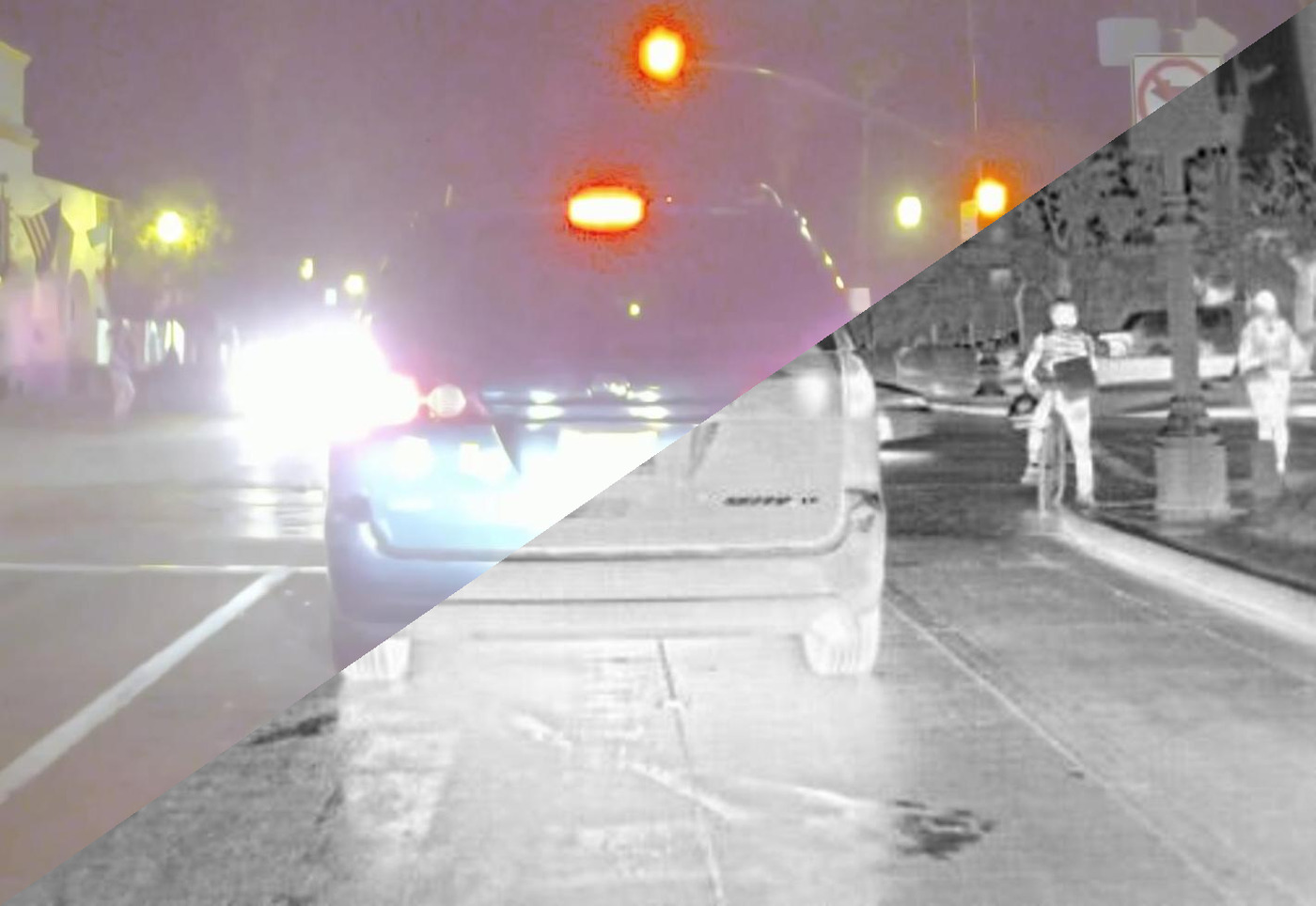} &
\includegraphics[width=0.24\columnwidth]
{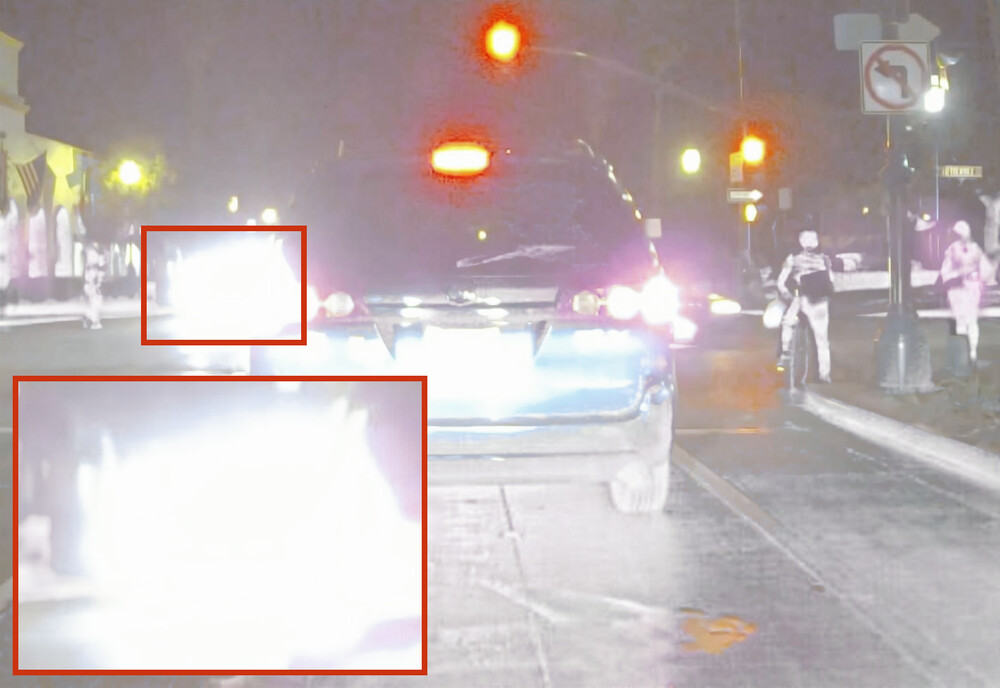} &
\includegraphics[width=0.24\columnwidth]
{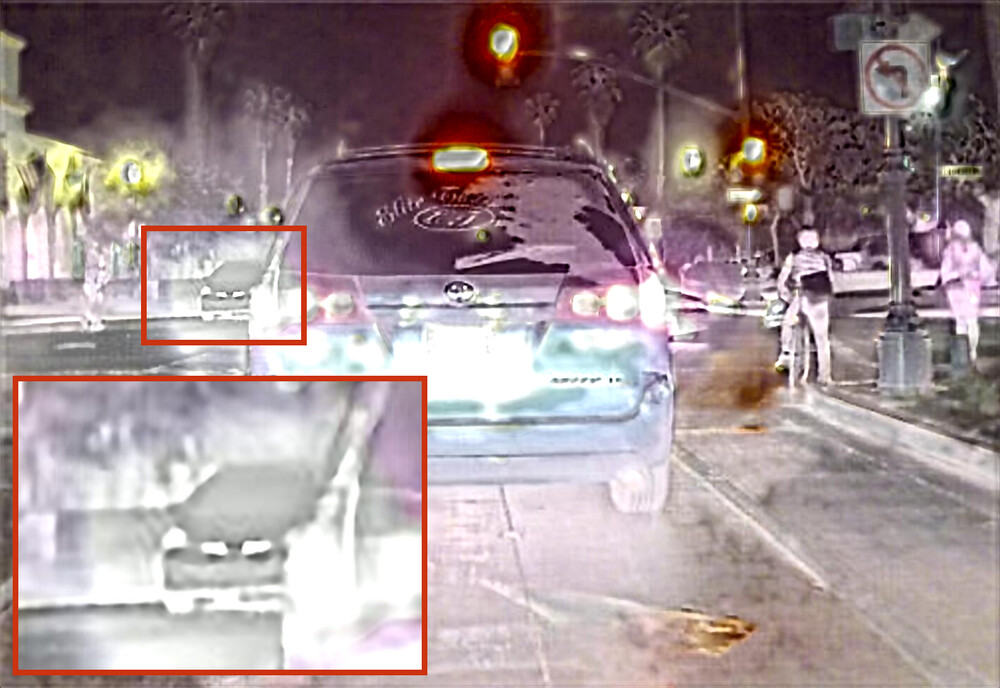} &
\includegraphics[width=0.24\columnwidth]
{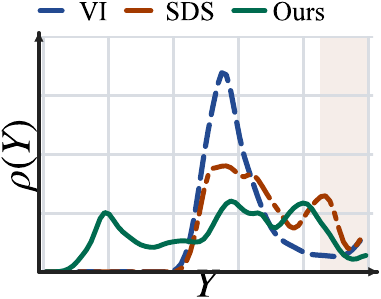}
\\
{\small VI / IR} &
{\small SDSFusion} &
{\small Ours} &
{\small Luminance}
\\[0.8mm]

\includegraphics[width=0.24\columnwidth]
{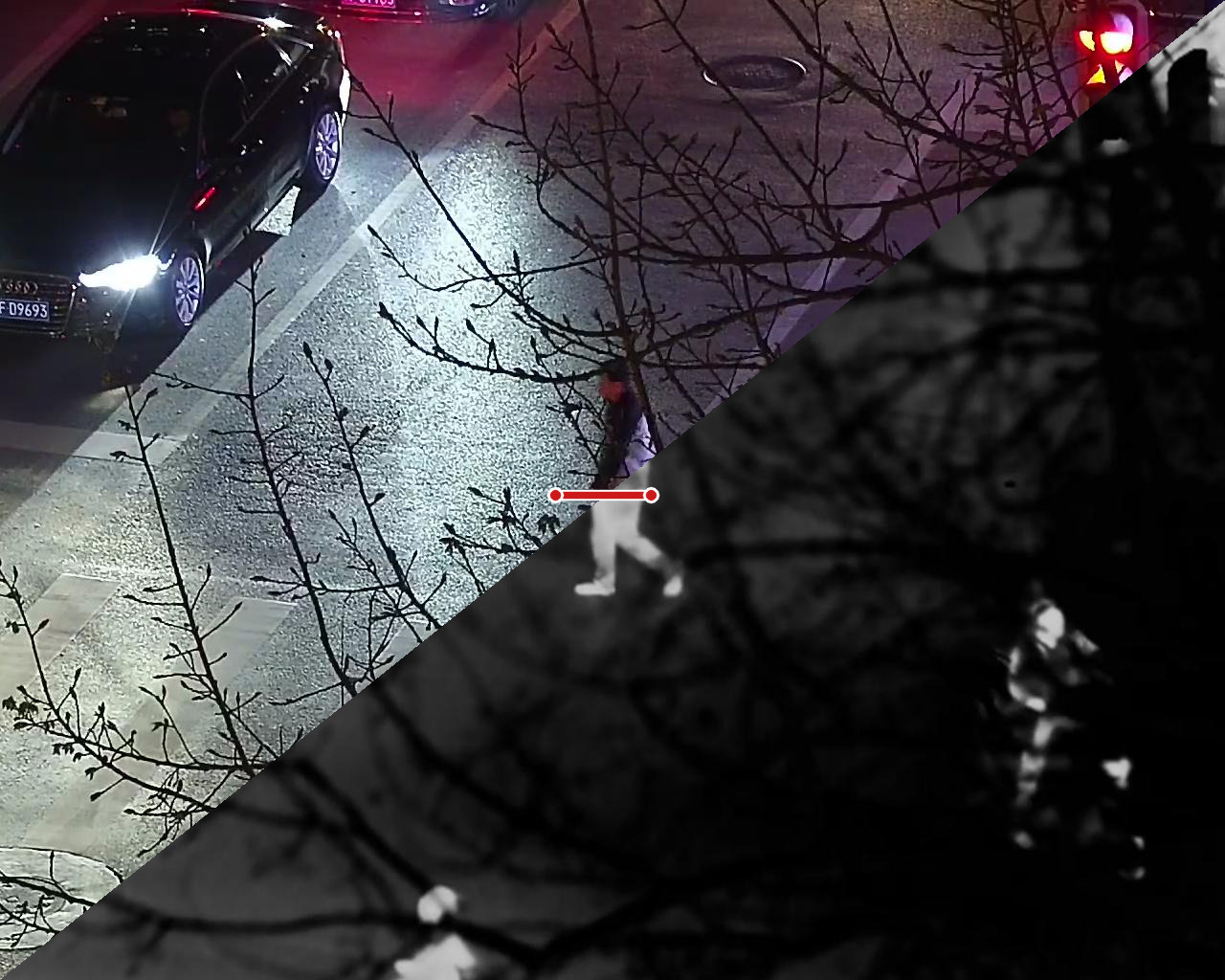} &
\includegraphics[width=0.24\columnwidth]
{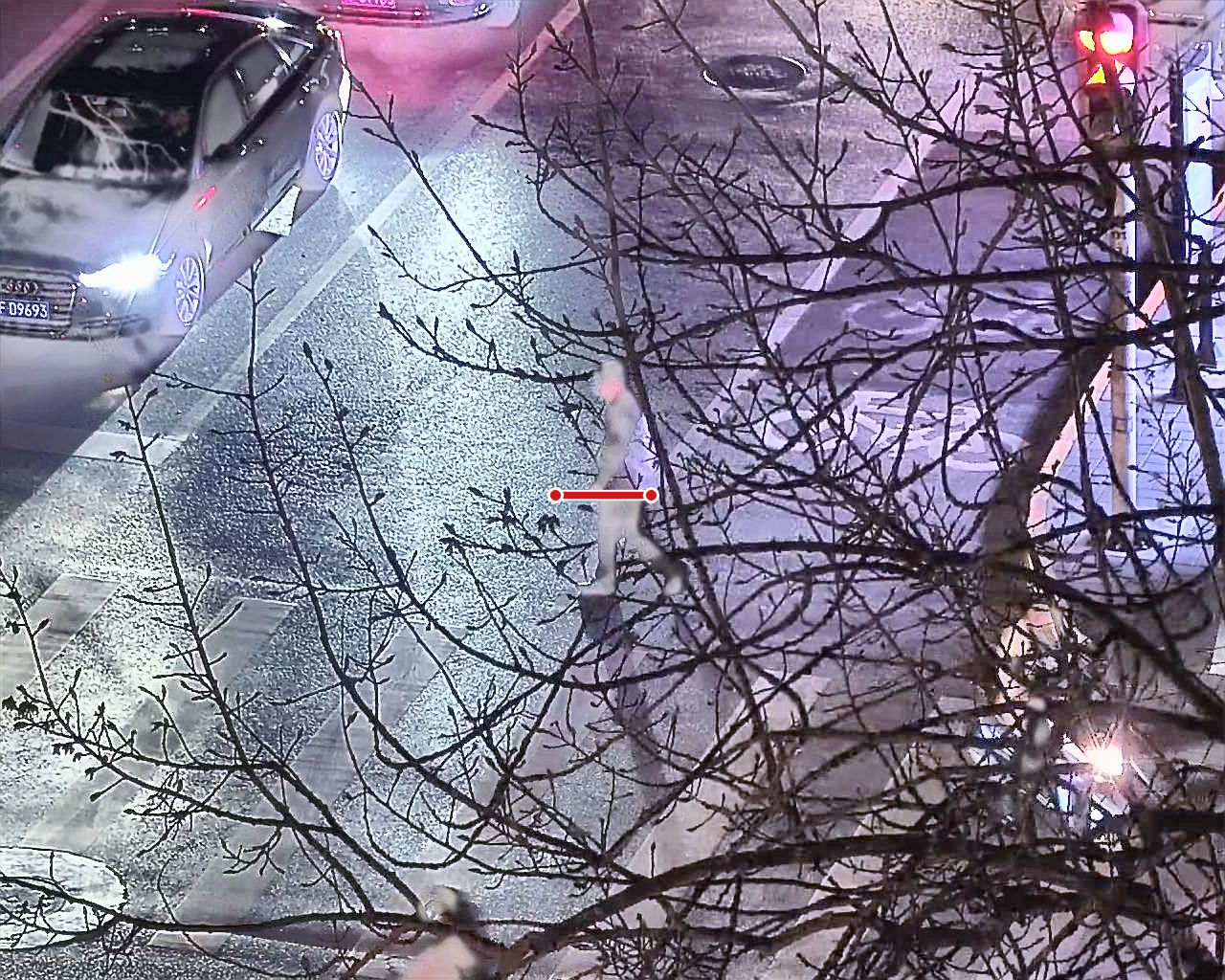} &
\includegraphics[width=0.24\columnwidth]
{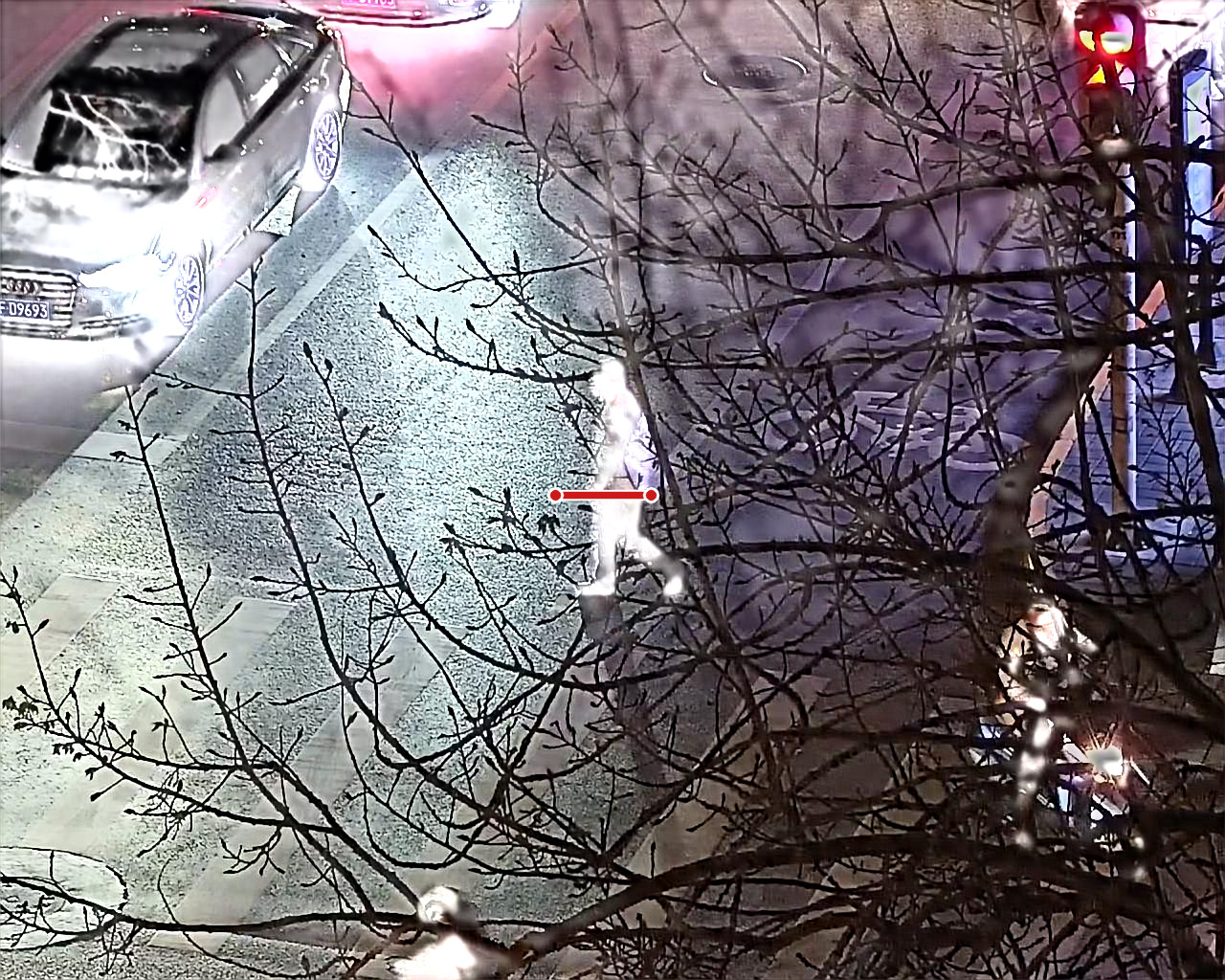} &
\includegraphics[width=0.24\columnwidth]
{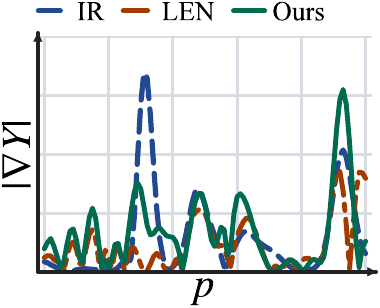}
\\
{\small VI / IR} &
{\small LENFusion} &
{\small Ours} &
{\small Gradient}
\\
\end{tabular}

\caption{SDSFusion produces excessive high-luminance regions on RoadScene, while LENFusion weakens infrared-supported pedestrian boundaries on LLVIP. Our method better preserves balanced luminance and boundary gradients.}
\label{fig:intro_gaps}
\end{figure}

For luminance reconstruction, increasing visible luminance may also brighten the background and reduce local target-to-background contrast, thereby weakening IR-target saliency. As shown in the upper part of Fig.~\ref{fig:intro_gaps}, SDSFusion produces excessively high-luminance regions on the RoadScene sample. For structural fusion, broad IR responses may dominate fine VI details, while under- or over-exposed VI regions provide weak or unreliable local contrast, causing useful textures to be lost in the fused image. As shown in the lower part of Fig.~\ref{fig:intro_gaps}, LENFusion weakens the infrared-supported pedestrian boundary on the LLVIP sample. These observations suggest that structural fusion and luminance reconstruction should be modeled separately but coordinated within a unified framework.

To address these limitations, we propose a two-stage framework that separates structural fusion from luminance reconstruction. For texture fusion, Stage I uses one-way infrared structural guidance in Infrared-Guided Visible Retinex Decomposition (IGVRD) to remove degraded VI illumination before fusion. Stage II then employs Recurrent Texture Fusion and Exposure Refinement (RTFER), with gated intra-modal enhancement and gated inter-modal texture transfer. The recurrent design allows VI and IR structures to be refined over multiple steps instead of being mixed once, which helps reduce texture loss caused by luminance imbalance. For exposure refinement, RTFER maintains and recurrently updates an independent exposure map, supervised during training by complementary guidance derived from visible and infrared luminance. To apply the updated exposure map, guided filtering first decomposes the texture stream into a low-frequency component and a high-frequency residual. The exposure map modulates only the low-frequency component, after which the residual is restored to preserve fine details. As shown in Fig.~\ref{fig:intro_gaps}, compared with LENFusion on LLVIP and SDSFusion on RoadScene, our method retains more local texture during fusion and produces a more uniform and reasonable luminance distribution. Extensive experiments on LLVIP, MSRS, and RoadScene, together with ablation studies and downstream evaluations, show that RTEF-Net consistently delivers high-quality fusion results across diverse low-light scenes and boosts pedestrian-detection performance.

Our main contributions are summarized as follows:

\begin{itemize}
\item We propose the Recurrent Texture-Exposure Fusion Network, a recurrent framework that separates structural fusion from exposure reconstruction, enhancing texture preservation and exposure quality.

\item We develop a recurrent texture fusion module with intra-modal enhancement and inter-modal transfer to preserve structures from visible and infrared images.

\item We develop an exposure-reconstruction mechanism with guidance maps and detail-preserving exposure modulation for flexible, spatially adaptive exposure adjustment.
\end{itemize}

\section{Related Work}
In this section, we review the most relevant works: visible-infrared image fusion and low-light image fusion.

\subsection{Visible-Infrared Image Fusion}
Visible-infrared image fusion (VIF) has evolved from multi-scale and optimization-based approaches to learning-based models designed for visual quality and downstream perception~\citep{ma2019survey,zhang2023vifdl,liu2025datacompat}. DenseFuse, U2Fusion, and RFN-Nest learn fused representations using encoder--decoder architectures, residual fusion, or unified unsupervised learning~\citep{li2019densefuse,xu2022u2fusion,li2021rfnnest}. Subsequent methods enhance cross-modal interaction through feature decomposition and attention mechanisms~\citep{zhao2023cddfuse,li2024crossfuse,jian2024rethinking}, while language-guided losses introduce semantic constraints into the fusion process~\citep{wang2024language}. However, these methods generally integrate structural and luminance information within a shared fusion pathway. In contrast, RTEF-Net decouples recurrent texture transfer from exposure reconstruction through dedicated texture-state and exposure-map update paths.

\subsection{Image Fusion for Low-Light Enhancement}
Retinex-based methods model image formation by separating reflectance from illumination, while recurrent models progressively restore degraded observations~\cite{land1971retinex,wei2018retinexnet,luo2025rcnet}. Recent physics-based vision challenges further highlight combining such imaging priors with deep networks for low-light enhancement, HDR imaging, and downstream detection~\cite{fu2024technique}. Because nighttime scenes often exhibit both darkness and localized over-exposure, subsequent VIF works address complex illumination and exposure errors~\cite{peng_bicfusion_2025,liang2024pefusion,xie_overexposed_2025,wang2026epofusion}. Similarly, unified single-modality exposure restoration decouples linear illumination correction from frequency-adaptive detail enhancement to handle both under- and over-exposure~\cite{zhang2026unified}. Nevertheless, in low-light VIF, structural fusion and luminance correction remain largely coupled within one pathway, whereas RTEF-Net decouples their recurrent updates to jointly achieve detail-preserving exposure correction and cross-modal fusion.

\section{Method}
In this section, we introduce formulation, motivation, architecture, and training strategy.
\begin{figure}[t]
\centering
\includegraphics[width=\columnwidth]{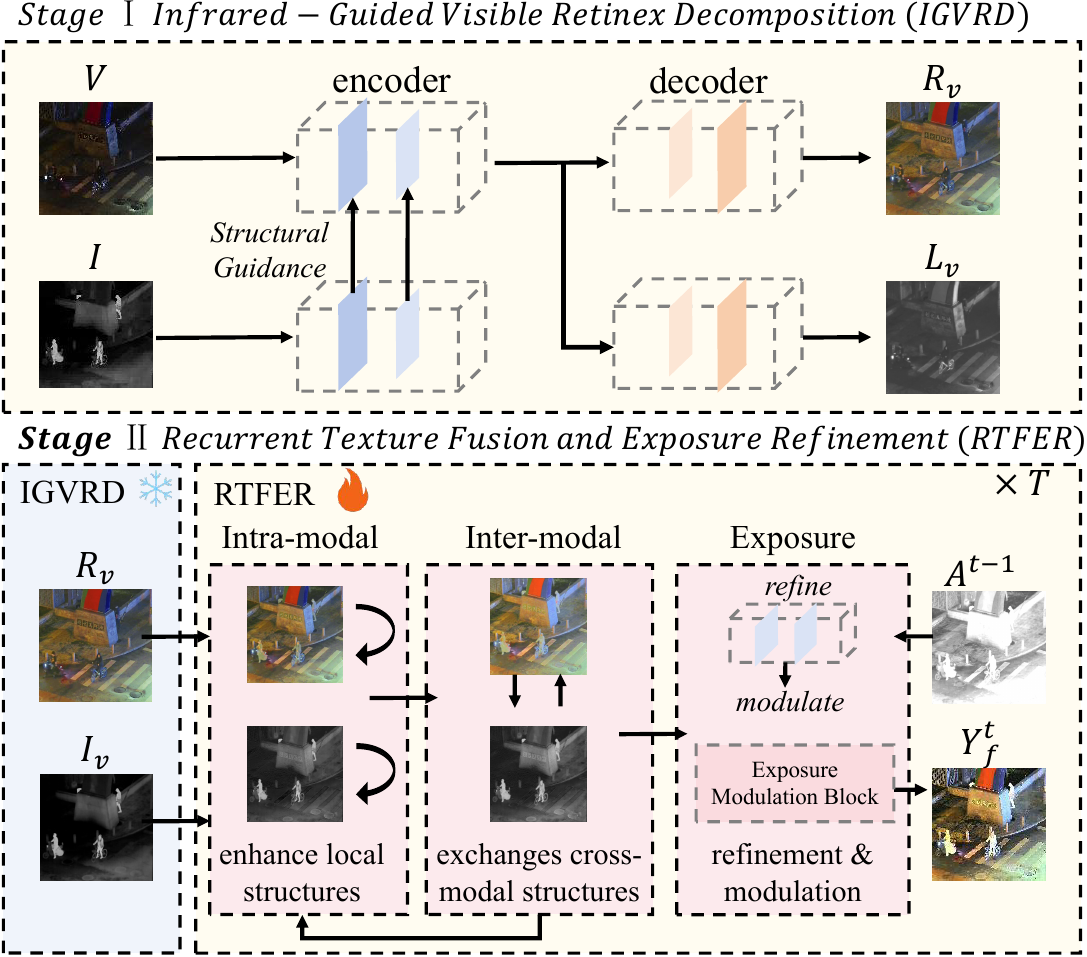}
\caption{RTEF-Net overview. In Stage I, IGVRD separates visible reflectance and illumination with one-way infrared structural guidance; in Stage II, RTFER recurrently fuses texture and refines exposure to produce the fused image.}
\label{fig:method_overview}
\end{figure}

\begin{figure*}[t]
\centering
\includegraphics[width=\textwidth]{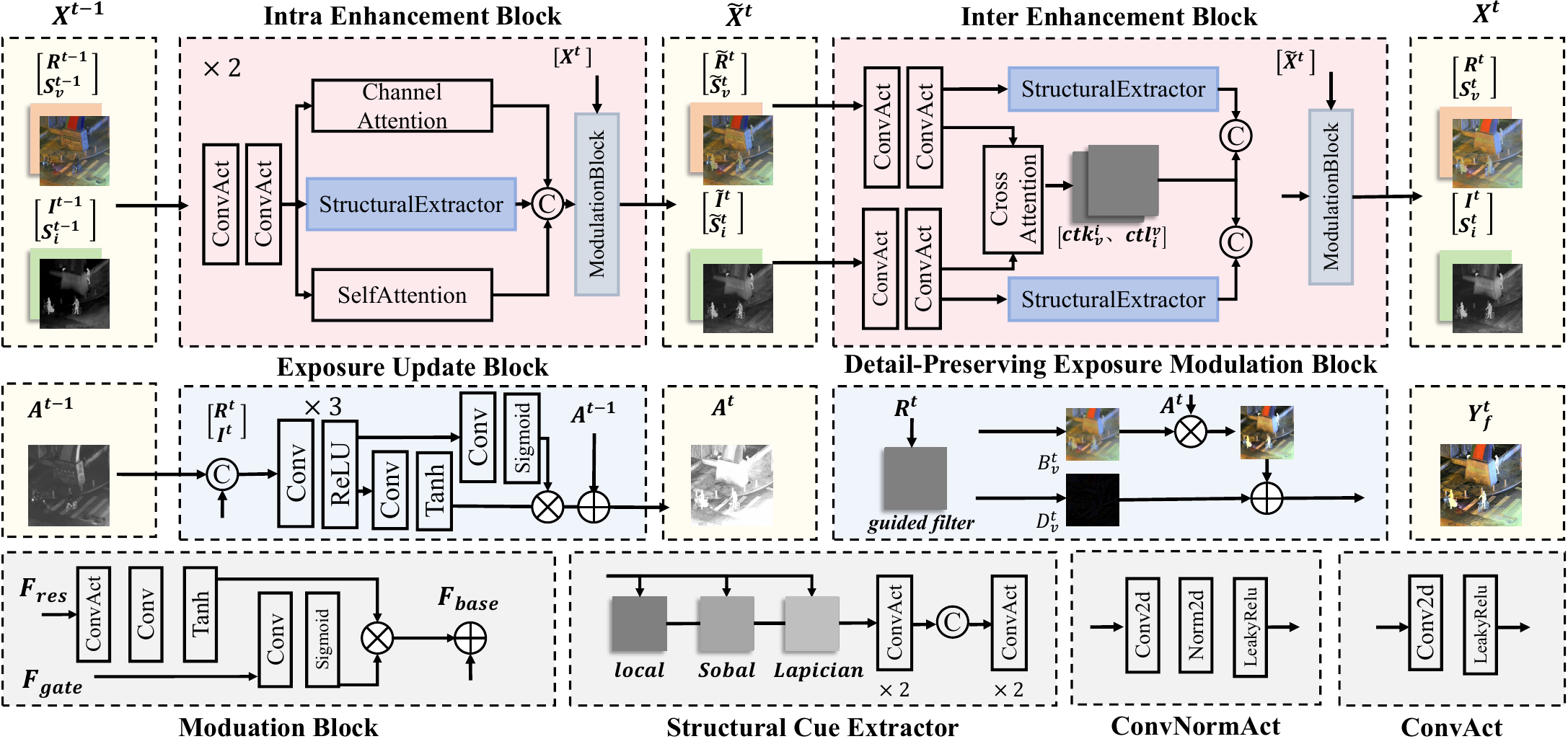}
\caption{Architecture of an RTFER cell. Complementary visible and infrared textures are progressively enhanced and exchanged through recurrent fusion, while an independent exposure map is iteratively refined for detail-preserving exposure modulation.}
\label{fig:rtfer_stage}
\end{figure*}

\subsection{Formulation and Motivation}
Given a three-channel visible image $\mathbf{V}\in\mathbb{R}^{3\times H\times W}$ and a single-channel infrared image $\mathbf{I}\in\mathbb{R}^{1\times H\times W}$, Recurrent Texture-Exposure Fusion Network (RTEF-Net) predicts a three-channel fused image $\mathbf{F}\in\mathbb{R}^{3\times H\times W}$:
\begin{equation}
\mathbf{F}
=\mathcal{F}(\mathbf{V},\mathbf{I};\theta),
\label{eq:overall_mapping}
\end{equation}
where $\mathcal{F}$ denotes RTEF-Net parameterized by $\theta$, and $H$ and $W$ denote the image height and width. RTEF-Net decouples texture fusion from exposure reconstruction while jointly modeling exposure fusion and illumination correction. In Stage I, a lightweight Retinex network separates degraded illumination from the visible image to obtain reliable texture features. In Stage II, recurrent bidirectional gated transfer progressively integrates complementary visible and infrared structures. Meanwhile, the exposure map is iteratively refined under visible- and infrared-derived guidance, enabling spatially adaptive exposure reconstruction while preserving infrared-target saliency.

\subsection{Infrared-Guided Visible Retinex Decomposition}
Infrared-Guided Visible Retinex Decomposition (IGVRD) separates degraded illumination from visible structural information before recurrent fusion. Under one-way infrared guidance, it decomposes the visible image as
\begin{equation}
\begin{aligned}
(\mathbf{R}^{0},\mathbf{L}^{0})
&=\mathcal{D}_{\mathrm{IGVRD}}\left(
\mathbf{V},\mathcal{G}_{i\rightarrow v}(\mathbf{I})
\right),\\
\widehat{\mathbf{V}}
&=\mathbf{R}^{0}\odot\mathbf{L}^{0},
\end{aligned}
\label{eq:igvrd_overview}
\end{equation}
where $\mathbf{R}^{0}$ and $\mathbf{L}^{0}$ denote the initial visible reflectance/texture and illumination, respectively. $\mathcal{G}_{i\rightarrow v}$ provides infrared structural guidance, and $\widehat{\mathbf{V}}$ is the reconstructed visible image. The superscript $0$ denotes the initial recurrent state.

As shown in Fig.~\ref{fig:method_overview}, IGVRD adopts an encoder--decoder architecture with separate visible and infrared projection branches. The infrared guidance module extracts complementary local-detail, Laplacian, and Sobel cues from the infrared input. The local-detail cue is obtained by mean subtraction, while each cue branch applies a learnable convolution for feature refinement. The refined multi-scale cues are then fused and adaptively gated into the visible encoder to support structural representation learning. Finally, the decoder predicts the initial reflectance $\mathbf{R}^{0}$ and illumination $\mathbf{L}^{0}$ through two sigmoid heads.

\subsection{Recurrent Texture Fusion and Exposure Refinement}

Recurrent Texture Fusion and Exposure Refinement (RTFER) progressively integrates complementary visible and infrared structures while refining exposure. As shown in Fig.~\ref{fig:rtfer_stage}, Stage II consists of $T$ RTFER cells with non-shared parameters, where $T=3$ in the main configuration. Each cell contains intra-modal enhancement, bidirectional texture transfer, exposure-map refinement, and Detail-Preserving Exposure Modulation. Modality-specific recurrent states are propagated across cells to maintain information continuity and stabilize the refinement process.

The recurrent process is formulated as
\begin{equation}
\begin{aligned}
\boldsymbol{\Omega}^{t}
&=\Phi^{t}(\boldsymbol{\Omega}^{t-1})
=\left(\mathbf{R}^{t},\mathbf{I}^{t},\mathbf{A}^{t}\right),\\
\mathbf{F}
&=\mathcal{R}(\boldsymbol{\Omega}^{T}),
\end{aligned}
\label{eq:rtfer_overview}
\end{equation}
where $\mathbf{R}^{t}$ and $\mathbf{I}^{t}$ are the visible and infrared texture streams, and $\mathbf{A}^{t}$ is the exposure map at cycle $t$. The exposure map is initialized as $\mathbf{A}^{0}=\mathbf{L}^{0}$. After the final cycle, $\mathcal{R}$ applies the refined exposure map to reconstruct the final fused image, maintaining effective coordination between texture fusion and exposure refinement.

\noindent\textbf{Intra-Modal Enhancement Block.}
The intra-modal block strengthens reliable modality-specific details and suppresses modality-specific noise before cross-modal transfer. Let $\mathbf{X}_{v}^{t}\equiv\mathbf{R}^{t}$ and $\mathbf{X}_{i}^{t}\equiv\mathbf{I}^{t}$. For $m\in\{v,i\}$, the block maps $\mathbf{X}_{m}^{t-1}$ to the enhanced representation $\widetilde{\mathbf{X}}_{m}^{t}$:
\begin{equation} \widetilde{\mathbf{X}}_{m}^{t} =\mathcal{I}_{m}^{t}\!\left( \mathbf{X}_{m}^{t-1} \right),\quad m\in\{v,i\}, \label{eq:intra_texture} \end{equation}
where $\mathcal{I}_{m}^{t}$ includes channel attention, self-attention, a Structural Cue Extractor, gated residual enhancement, and internal state synchronization. This process preserves reliable modality-specific textures and reduces noisy responses.

\noindent\textbf{Inter-Modal Enhancement Block.}
The inter-modal block transfers complementary structure between modalities. Each modality serves as both target and source, allowing complementary visible and infrared details to be exchanged in both directions. For a target--source pair $(m,n)\in\{(v,i),(i,v)\}$, the block transfers information from source $n$ to target $m$:
\begin{equation}
\mathbf{X}_{m}^{t}
=\mathcal{M}_{n\rightarrow m}^{t}\left(
\widetilde{\mathbf{X}}_{m}^{t};\widetilde{\mathbf{X}}_{n}^{t}
\right),
\label{eq:inter_texture}
\end{equation}
where $\mathcal{M}_{n\rightarrow m}^{t}$ includes source--target-aware attention, a Structural Cue Extractor, gated transfer, and internal state synchronization. The $i\rightarrow v$ and $v\rightarrow i$ transfers are performed separately to integrate complementary textures from both modalities.

\noindent\textbf{Exposure Update Block.}
The exposure-update block maintains a dedicated exposure state so that luminance correction can be refined without directly altering the texture states. The illumination feature $\mathbf{L}^{0}$ from IGVRD initializes the exposure map $\mathbf{A}^{0}$. At cycle $t$, the block updates the previous exposure map using the current visible and infrared texture streams:
\begin{equation}
\mathbf{A}^{t}
=\mathcal{H}^{t}\left(
\mathbf{R}^{t},
\mathbf{I}^{t},
\mathbf{A}^{t-1}\right),
\label{eq:recurrent_exposure}
\end{equation}
where $\mathcal{H}^{t}$ denotes the exposure-update operator at cycle $t$. The updated map is passed to the next cell and progressively refined across recurrent cycles. This independent update path uses information from both texture streams without modifying their recurrent states.

\noindent\textbf{Detail-Preserving Exposure Modulation Block.}
Detail-Preserving Exposure Modulation adjusts low-frequency luminance while protecting high-frequency details from direct exposure modulation. Specifically, we apply the classical guided filter (GF)~\citep{he2013guided} to decompose the visible reflectance/texture stream $\mathbf{R}^{t}$ into an edge-preserving base and a residual detail component. The luminance of $\mathbf{R}^{t}$ serves as the guidance image, while $\mathbf{R}^{t}$ is used as the filtering input. The exposure map is then applied to the base, after which the residual details are restored:
\begin{equation}
\begin{aligned}
\mathbf{B}_{v}^{t}
&=\operatorname{GF}(\mathbf{R}^{t}),\\
\mathbf{Y}_{f}^{t}
&=\mathbf{B}_{v}^{t}\odot\mathbf{A}^{t}
+\left(\mathbf{R}^{t}-\mathbf{B}_{v}^{t}\right),
\end{aligned}
\label{eq:detail_preserving_exposure_modulation}
\end{equation}
where $\mathbf{B}_{v}^{t}$ and $\mathbf{Y}_{f}^{t}$ denote the low-frequency base and reconstructed fused luminance at cycle $t$, respectively. The residual $\mathbf{R}^{t}-\mathbf{B}_{v}^{t}$ is restored without direct exposure modulation, so $\mathbf{A}^{t}$ adjusts only the low-frequency base while preserving fine high-frequency structures.

\noindent\textbf{Exposure-Target Construction.}
All targets are constructed in the luminance domain. Let $\mathbf{Y}_{v}$ and $\mathbf{Y}_{i}$ denote the visible and infrared luminance, respectively, and let $\mathbf{V}_{\max}$ be the channel-wise maximum of the visible image. The visible-derived exposure target is constructed as
\begin{equation}
\begin{aligned}
\mathbf{O}_{v}
&=\mathcal{B}\!\left[
\mathcal{S}_{\tau_y}(\mathbf{Y}_{v})
\odot
\mathcal{S}_{\tau_m}(\mathbf{V}_{\max})
\right],\\
\widetilde{\mathbf{Y}}_{v}
&=\min\left(
\mathcal{C}(\mathbf{Y}_{v}),
1-\mathbf{O}_{v}(1-\kappa)
\right),\\
\mathbf{Y}_{v}^{\star}
&=(1-\beta\mathbf{O}_{v})
\odot\widetilde{\mathbf{Y}}_{v}
+\beta\mathbf{O}_{v}
\odot\mathcal{N}(\mathbf{Y}_{i}),
\end{aligned}
\label{eq:expect_vi}
\end{equation}
where $\mathbf{O}_{v}$ is a soft over-exposure mask and $\mathbf{Y}_{v}^{\star}$ is the visible-derived exposure guidance map. The operators $\mathcal{S}$, $\mathcal{B}$, $\mathcal{C}$, and $\mathcal{N}$ denote soft thresholding, mask smoothing, luminance correction, and normalization, respectively. Specifically, $\mathcal{C}$ combines percentile-based normalization with weighted histogram equalization to construct an exposure-corrected visible reference. The corrected luminance is then spatially suppressed in over-exposed regions, where normalized infrared information is introduced as an additional complementary reference. The thresholds $\tau_y$ and $\tau_m$, the luminance cap $\kappa$, and the mixing coefficient $\beta$ are hyperparameters.

The infrared-derived exposure target preserves the infrared spatial distribution while matching its spatial mean and standard deviation to those of the visible-derived exposure target:
\begin{equation}
\mathbf{Y}_{i}^{\star}
=\operatorname{MatchStats}(\mathbf{Y}_{i};\mathbf{Y}_{v}^{\star}),
\label{eq:expect_ir}
\end{equation}
where $\mathbf{Y}_{i}^{\star}$ denotes the infrared-derived exposure guidance map. To perform the alignment, we standardize the infrared luminance, rescale it using the spatial mean and standard deviation of $\mathbf{Y}_{v}^{\star}$, and clip the result to the valid luminance range. This operation preserves the relative spatial distribution of infrared responses while aligning their global brightness and contrast with the visible-derived target, thereby avoiding an overly dark target caused by the lower luminance range of the infrared image. The combined guidance map $\mathbf{Y}_{f}^{\star}$ is the element-wise maximum of $\mathbf{Y}_{v}^{\star}$ and $\mathbf{Y}_{i}^{\star}$, retaining the stronger response from the two guidance maps.

\subsection{Training Strategy}
\noindent\textbf{Stage I: IGVRD Decomposition Strategy.}
IGVRD is trained using the following loss function:
\begin{equation}
\mathcal{L}_{\mathrm{S1}}=
\mathcal{L}_{\mathrm{rec}}
+\lambda_{a}\mathcal{L}_{\mathrm{sm}}
+\lambda_{b}\mathcal{L}_{\mathrm{tex}}^{\mathrm{S1}}
+\lambda_{c}\mathcal{L}_{\mathrm{tone}},
\end{equation}
where $\mathcal{L}_{\mathrm{rec}}$ applies an $\ell_1$ reconstruction constraint between $\mathbf{R}^{0}\odot\mathbf{L}^{0}$ and $\mathbf{V}$ according to the Retinex image formation model. The illumination-smoothness loss $\mathcal{L}_{\mathrm{sm}}$ minimizes the mean absolute horizontal and vertical gradients of $\mathbf{L}^{0}$ to encourage spatially smooth illumination. The texture-preservation loss $\mathcal{L}_{\mathrm{tex}}^{\mathrm{S1}}$ applies a one-sided hinge penalty when the gradient magnitude of $\mathbf{R}^{0}$ is lower than the detached sum of the visible and grayscale-infrared gradient magnitudes. It encourages $\mathbf{R}^{0}$ to retain visible details and infrared-supported boundaries without directly reconstructing infrared intensity. The tone-preservation loss $\mathcal{L}_{\mathrm{tone}}$ computes the $\ell_1$ distance between the per-pixel RGB chromaticities of $\mathbf{R}^{0}$ and $\mathbf{V}$ after normalization by their channel sums. The coefficients $\lambda_a$, $\lambda_b$, and $\lambda_c$ balance the auxiliary losses.

\noindent\textbf{Stage II: RTFER Fusion Strategy.}
The Stage II objective consists of texture, exposure, chroma-preservation, and range-constraint terms:
\begin{equation}
\mathcal{L}_{\mathrm{S2}}
=\mathcal{L}_{\mathrm{tex}}+\mathcal{L}_{\mathrm{exp}}
+\lambda_{d}\mathcal{L}_{\mathrm{chr}}
+\lambda_{e}\mathcal{L}_{\mathrm{rng}},
\end{equation}
where the texture and exposure losses are defined as
\begin{equation}
\begin{aligned}
\mathcal{L}_{\mathrm{tex}}
&=\lambda_{f}\mathcal{L}_{\mathrm{cyc}}
+\lambda_{g}\mathcal{L}_{\mathrm{final}},\\
\mathcal{L}_{\mathrm{exp}}
&=\lambda_{h}\mathcal{L}_{\mathrm{con}}
+\lambda_{i}\mathcal{L}_{\mathrm{ssim}}
+\lambda_{j}\mathcal{L}_{\mathrm{lf}}
+\lambda_{k}\mathcal{L}_{\mathrm{mean}},
\end{aligned}
\end{equation}
where $\mathcal{L}_{\mathrm{cyc}}$ and $\mathcal{L}_{\mathrm{final}}$ supervise the post-transfer streams $\mathbf{R}^{t}$ and $\mathbf{I}^{t}$, together with the cycle outputs $\mathbf{Y}_{f}^{t}$, using the stronger Sobel response from the visible and infrared inputs. For exposure supervision, $\mathcal{L}_{\mathrm{con}}$ and $\mathcal{L}_{\mathrm{ssim}}$ use the modality-specific guidance maps $\mathbf{Y}_{v}^{\star}$ and $\mathbf{Y}_{i}^{\star}$ to constrain local contrast and structure, whereas $\mathcal{L}_{\mathrm{lf}}$ and $\mathcal{L}_{\mathrm{mean}}$ use the combined guidance map $\mathbf{Y}_{f}^{\star}$ to constrain low-frequency luminance and global brightness. All exposure-related losses are applied only to the final-cycle exposure-modulated base $\mathbf{U}_{f}^{T}$, directly guiding the optimization of the recurrent exposure map. The terms $\mathcal{L}_{\mathrm{chr}}$ and $\mathcal{L}_{\mathrm{rng}}$ preserve visible chroma and constrain the fused output to the valid range, respectively. The coefficients $\lambda_d,\ldots,\lambda_k$ are scalar weights. This design separates texture supervision on the reflectance and texture streams from exposure supervision on the recurrent luminance path.

\section{Experiments}
In this section, we report the experimental setup, fusion-quality comparisons, ablation results, exposure-flexibility analysis, and downstream pedestrian-detection evaluation.

\begin{table}[t]
\centering
\small
\setlength{\tabcolsep}{0pt}
\begin{tabular*}{\columnwidth}{@{\extracolsep{\fill}}p{0.18\columnwidth}p{0.18\columnwidth}*{6}{Q{0.105\columnwidth}}@{}}
\toprule
Dataset & Method & EN$\uparrow$ & SF$\uparrow$ & SD$\uparrow$ & SCD$\uparrow$ & EME$\uparrow$ & ISGP$\uparrow$ \\
\midrule
LLVIP & DIVFusion & 6.98 & 13.76 & 38.04 & 1.30 & 3.03 & 0.93 \\
 & LENFusion & \underline{7.60} & \underline{32.87} & \underline{54.56} & 1.31 & \underline{9.29} & \underline{1.07} \\
 & DFVO & 7.22 & 24.74 & 47.17 & 0.99 & 7.03 & 0.89 \\
 & PIVFusion & 7.25 & 16.07 & 47.58 & \textbf{1.70} & 7.03 & 0.81 \\
 & SDSFusion & 7.33 & 19.36 & 48.11 & 1.51 & 5.24 & 0.96 \\
 & DRFusion & 7.36 & 22.18 & 48.25 & 1.48 & 6.73 & 0.99 \\
 & Ours & \textbf{7.69} & \textbf{34.70} & \textbf{61.43} & \underline{1.51} & \textbf{14.50} & \textbf{1.52} \\
\midrule
MSRS & DIVFusion & 6.74 & 8.75 & 33.60 & 1.44 & 2.79 & \underline{1.27} \\
 & LENFusion & \underline{7.09} & \underline{14.34} & \underline{50.94} & 1.20 & 6.37 & 1.15 \\
 & DFVO & 6.35 & 12.26 & 45.09 & 0.81 & 6.19 & 0.90 \\
 & PIVFusion & 6.11 & 8.77 & 36.41 & \underline{1.65} & \underline{6.70} & 0.95 \\
 & SDSFusion & 6.34 & 10.04 & 40.18 & \textbf{1.66} & 4.88 & 1.01 \\
 & DRFusion & 6.43 & 10.98 & 40.32 & 1.63 & 5.57 & 1.03 \\
 & Ours & \textbf{7.37} & \textbf{17.52} & \textbf{54.16} & 1.51 & \textbf{8.32} & \textbf{1.97} \\
\midrule
RoadScene & DIVFusion & 5.93 & 3.58 & 18.99 & 0.59 & 0.78 & 0.44 \\
 & LENFusion & \underline{7.29} & \underline{8.56} & \underline{48.28} & \textbf{1.45} & \underline{1.86} & \underline{0.78} \\
 & DFVO & 5.82 & 3.86 & 16.38 & 0.49 & 0.60 & 0.36 \\
 & PIVFusion & 6.72 & 5.86 & 34.87 & 1.34 & 1.10 & 0.48 \\
 & SDSFusion & 6.94 & 5.29 & 41.89 & 1.31 & 1.04 & 0.62 \\
 & DRFusion & 6.99 & 6.82 & 41.81 & 1.29 & 1.07 & 0.65 \\
 & Ours & \textbf{7.47} & \textbf{9.25} & \textbf{52.71} & \underline{1.40} & \textbf{3.85} & \textbf{1.33} \\
\bottomrule
\end{tabular*}
\caption{Fusion performance on image pairs from each dataset. Bold and underlined values indicate the best and second-best results within each dataset, respectively.}
\label{tab:original_input_comparison}
\end{table}

\subsection{Experimental Setup}
\begingroup
\noindent\textbf{Datasets.}
We use three visible-infrared datasets: LLVIP~\citep{jia2021llvip}, MSRS~\citep{tang2022piafusion}, and RoadScene~\citep{xu2022u2fusion}. LLVIP contains representative low-light pedestrian scenes, whereas MSRS and RoadScene cover diverse street and driving scenarios. We construct a 250-pair LLVIP training subset through careful luminance screening and manual review, comprising 60 daytime and 190 nighttime scenes under complex illumination. For evaluation, we select a fixed 50-pair subset from each dataset and strictly keep all modalities from the same scene in the same split to prevent data leakage.

\noindent\textbf{Implementation Details.}
All experiments are conducted on a single RTX 4090. All compared results are aligned to the visible-image resolution and evaluated using a unified implementation. IGVRD is first trained for 2000 epochs using $256\times256$ patches, a batch size of 16, Adam with $\beta_1=0.9$ and zero weight decay, and an initial learning rate of $10^{-4}$ halved every 80 epochs. The gradient norm is clipped to 1. RTFER is then trained for 200 epochs using the same patch size, optimizer, and clipping setting, with a batch size of 2 and a learning rate of $10^{-4}$ halved every 100 epochs. Its convolutional layers use Kaiming normal initialization. During Stage II, IGVRD remains frozen.

\noindent\textbf{Evaluation Metrics.}
We comprehensively evaluate fusion performance using five standard metrics~\citep{ma2019survey,zhang2020vifb,liu2025datacompat}: entropy (EN) for information content, spatial frequency (SF) for detail richness, standard deviation (SD) for contrast, sum of correlations of differences (SCD) for complementary source-information preservation, and enhancement measure evaluation (EME) for local exposure and contrast enhancement. We additionally define Infrared Strong-Gradient Preservation (ISGP) to measure magnitude and orientation consistency over the strongest 10\% of infrared gradients in the fused image. For all reported metrics, higher values are better.

\noindent{\textbf{Compared Methods.}}
We evaluate our RTEF-Net against state-of-the-art methods, including DIVFusion~\citep{zhang2022divfusion}, LENFusion~\citep{liu2024lenfusion}, DFVO~\citep{zhou2025dfvo}, PIVFusion~\citep{hua2025pivfusion}, SDSFusion~\citep{chen2025sdsfusion}, and DRFusion~\citep{shi2026drfusion}.
\endgroup

\begin{figure*}[t]
\centering
\setlength{\tabcolsep}{0.5mm}
\begin{tabular}{@{}*{8}{c}@{}}
\includegraphics[width=0.116\textwidth]{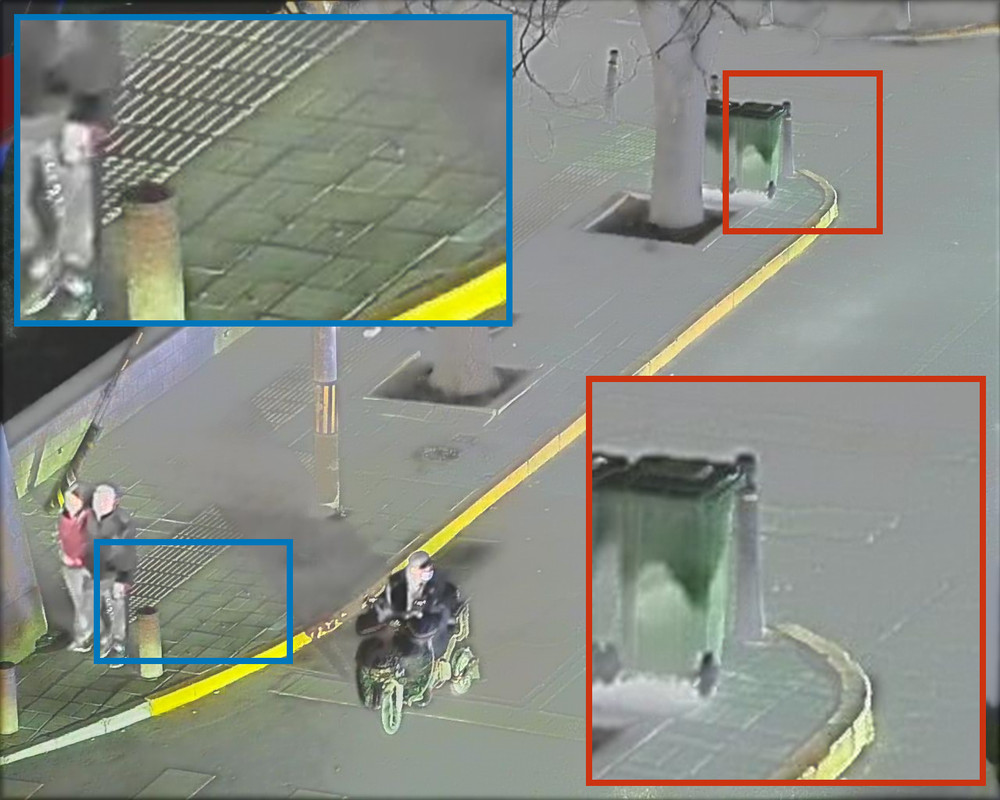} &
\includegraphics[width=0.116\textwidth]{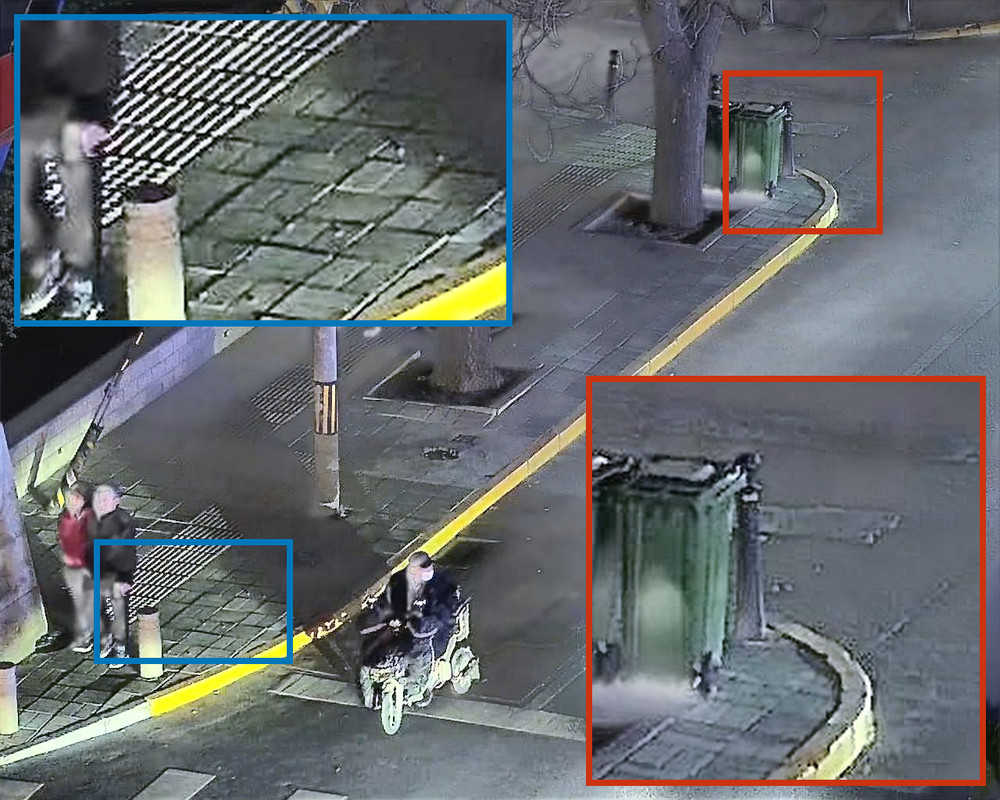} &
\includegraphics[width=0.116\textwidth]{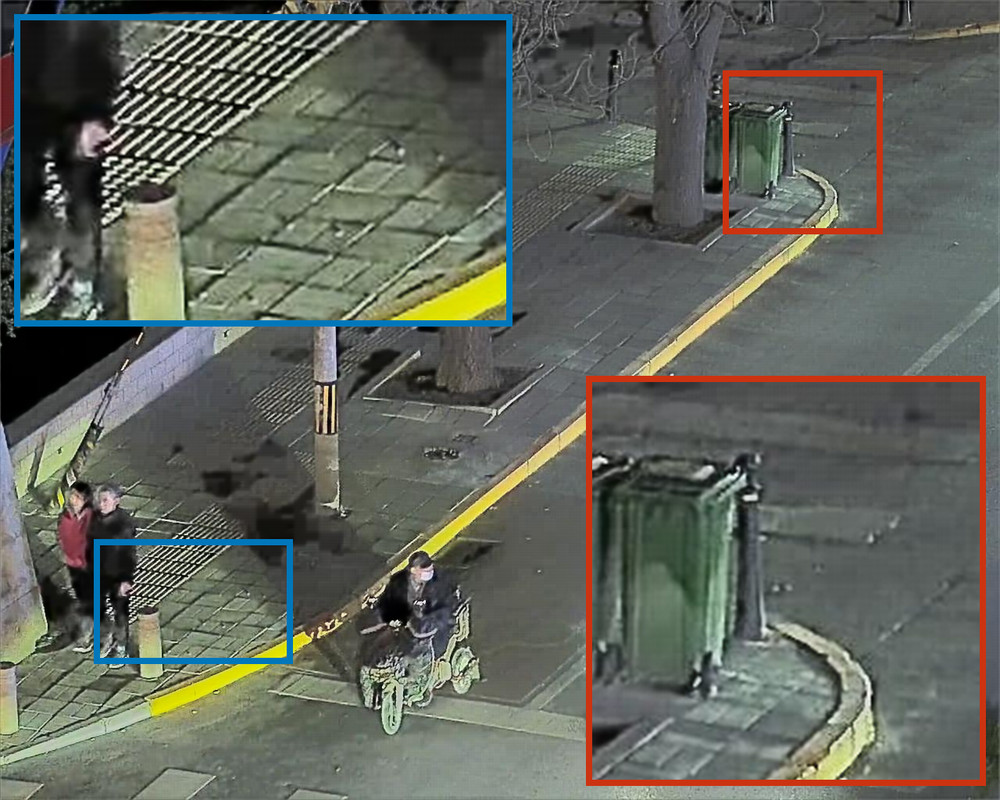} &
\includegraphics[width=0.116\textwidth]{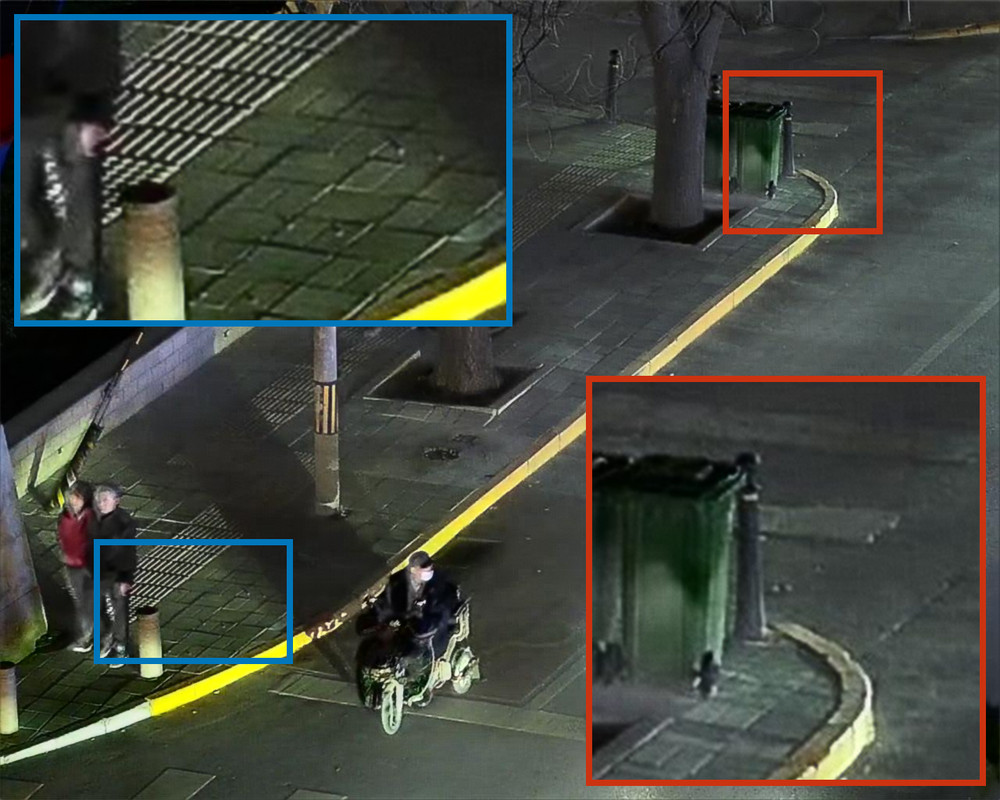} &
\includegraphics[width=0.116\textwidth]{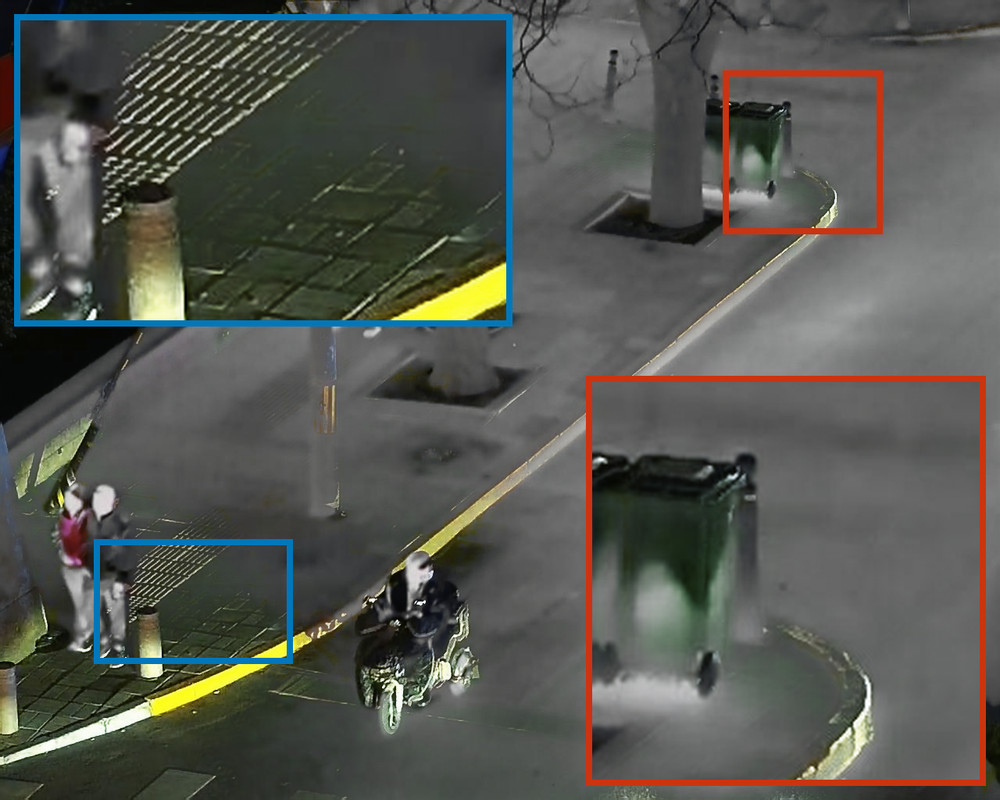} &
\includegraphics[width=0.116\textwidth]{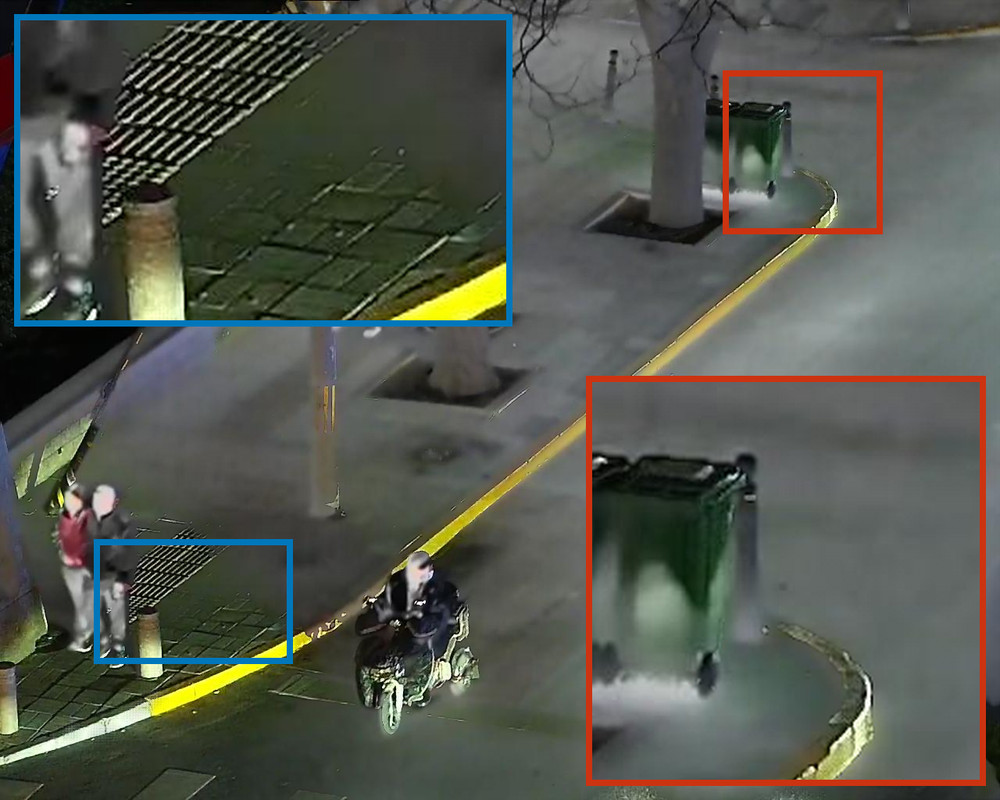} &
\includegraphics[width=0.116\textwidth]{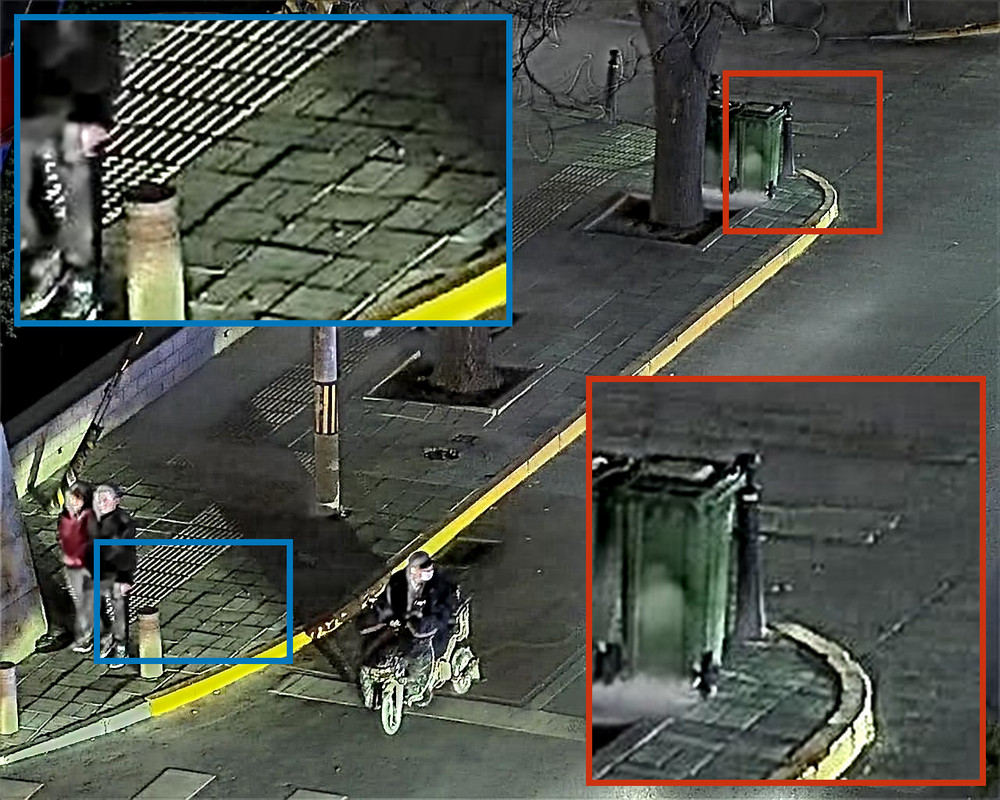} &
\includegraphics[width=0.116\textwidth]{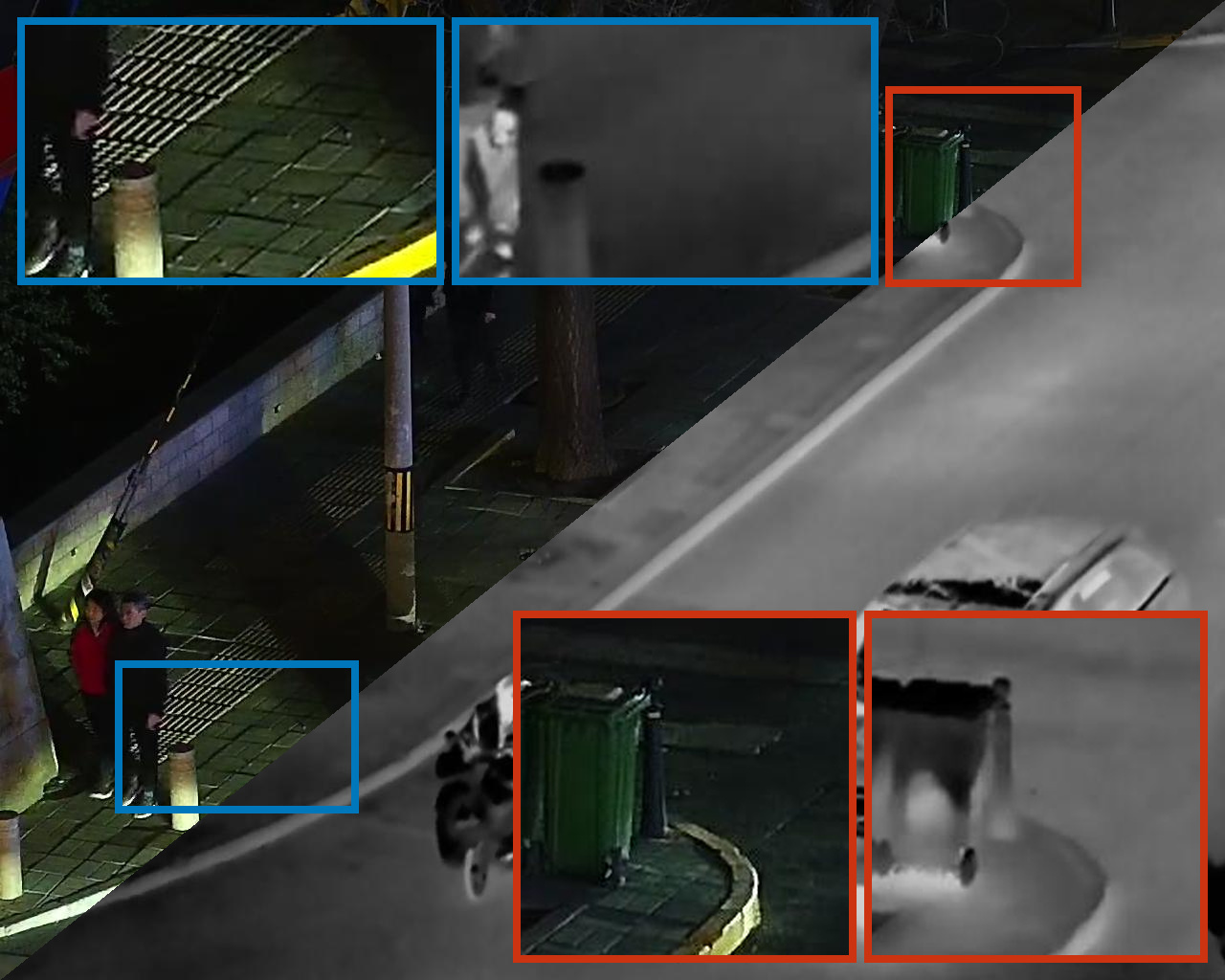} \\
{\small DIVFusion} &
{\small LENFusion} &
{\small DFVO} &
{\small PIVFusion} &
{\small SDSFusion} &
{\small DRFusion} &
{\small Ours} &
{\small VI / IR} \\[0.5mm]
\includegraphics[width=0.116\textwidth]{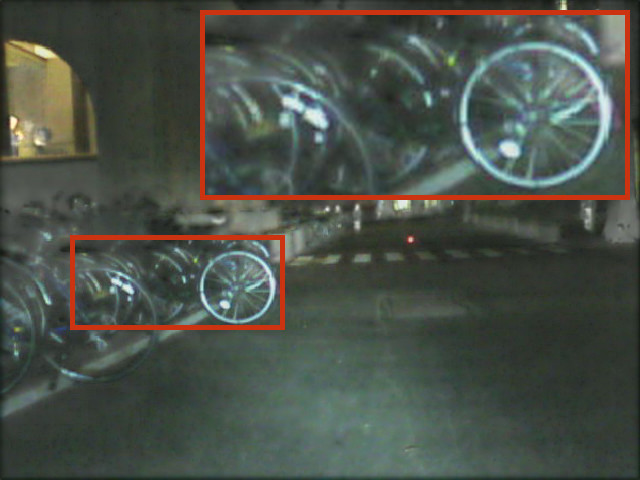} &
\includegraphics[width=0.116\textwidth]{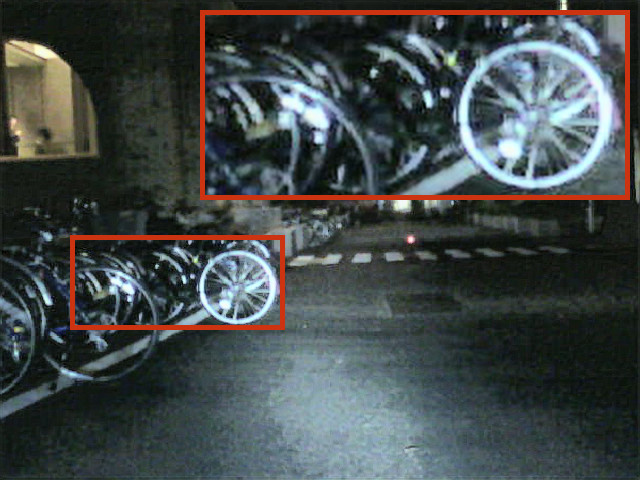} &
\includegraphics[width=0.116\textwidth]{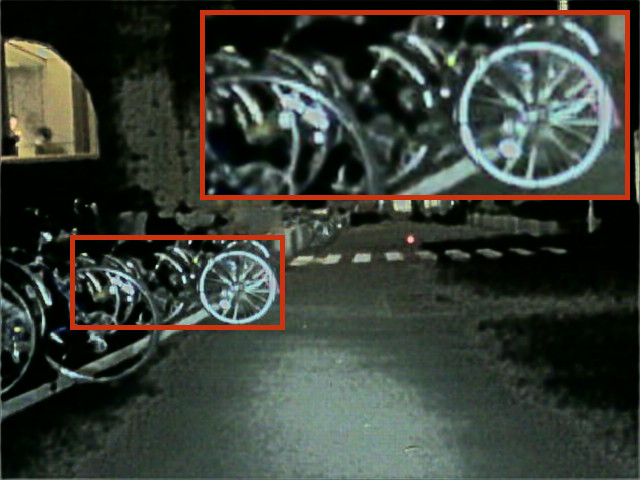} &
\includegraphics[width=0.116\textwidth]{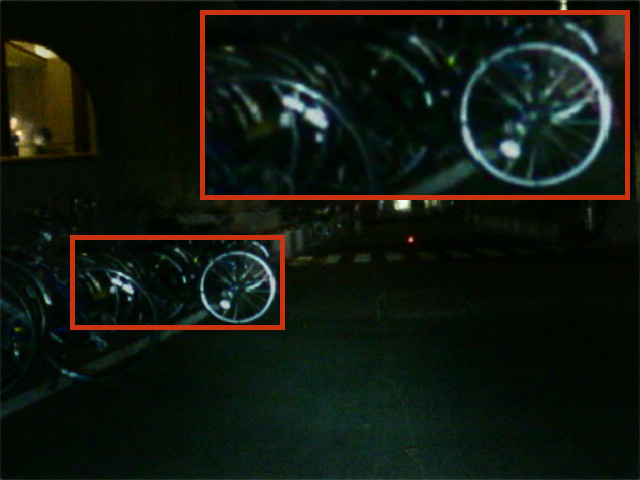} &
\includegraphics[width=0.116\textwidth]{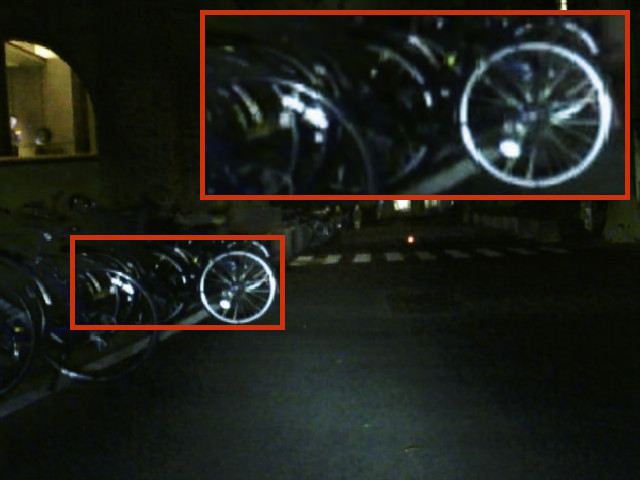} &
\includegraphics[width=0.116\textwidth]{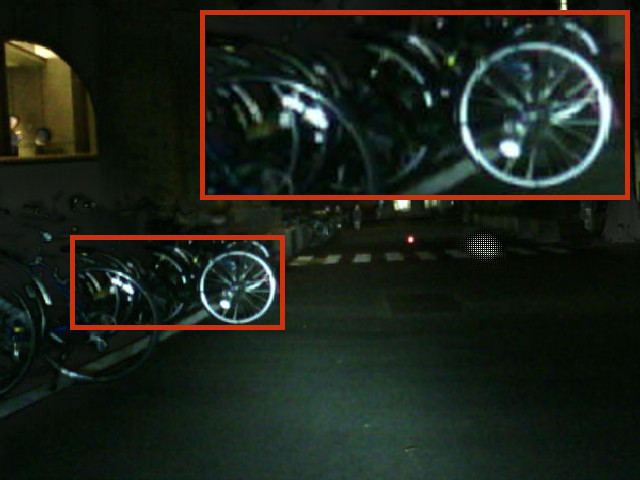} &
\includegraphics[width=0.116\textwidth]{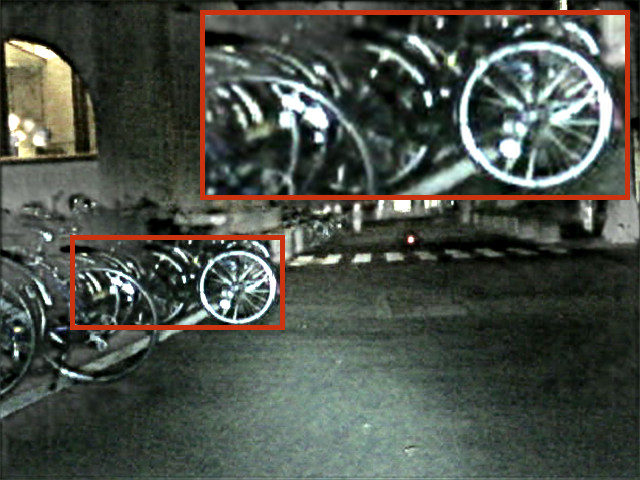} &
\includegraphics[width=0.116\textwidth]{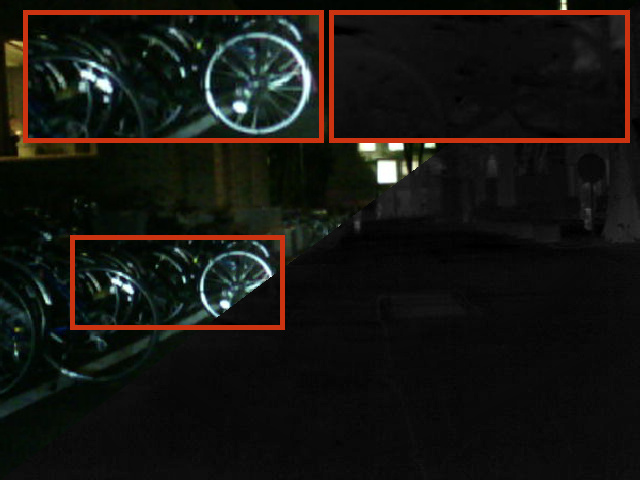} \\
{\small DIVFusion} &
{\small LENFusion} &
{\small DFVO} &
{\small PIVFusion} &
{\small SDSFusion} &
{\small DRFusion} &
{\small Ours} &
{\small VI / IR} \\[0.5mm]
\includegraphics[width=0.116\textwidth]{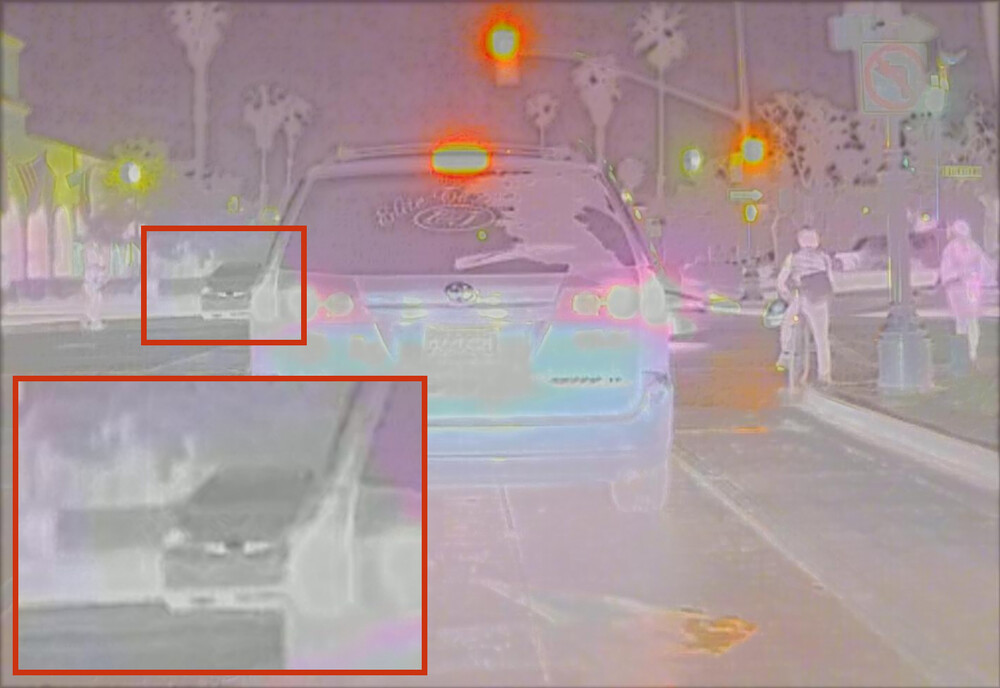} &
\includegraphics[width=0.116\textwidth]{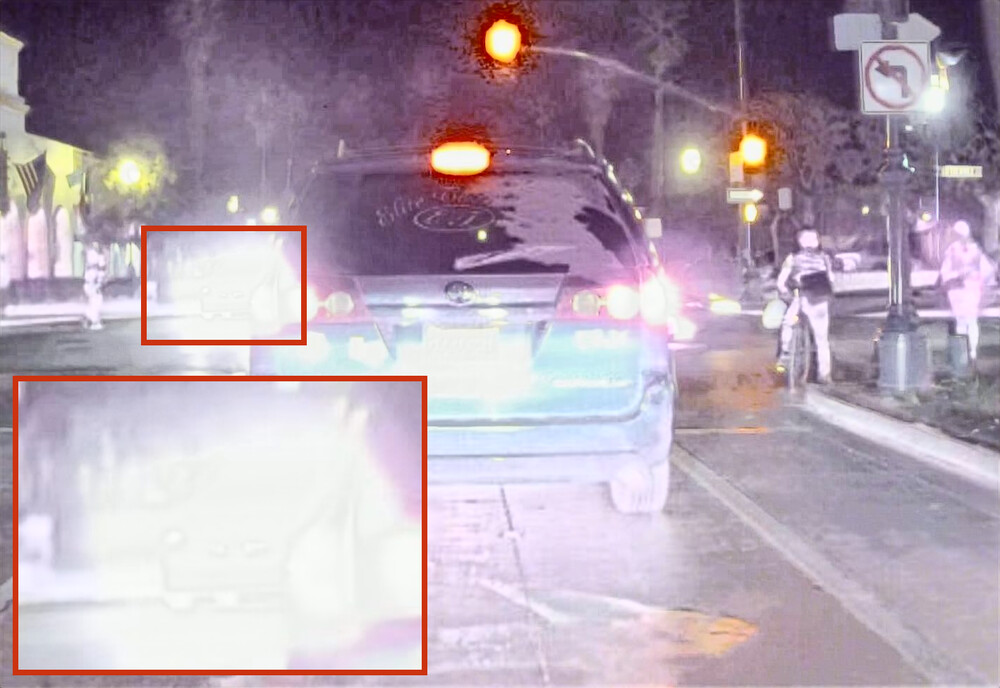} &
\includegraphics[width=0.116\textwidth]{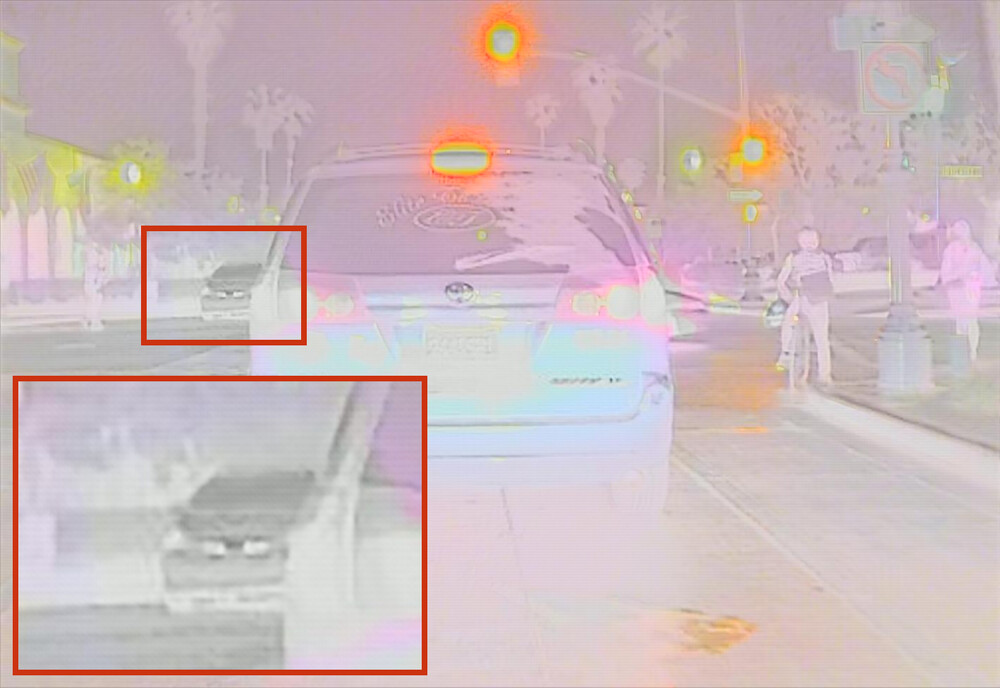} &
\includegraphics[width=0.116\textwidth]{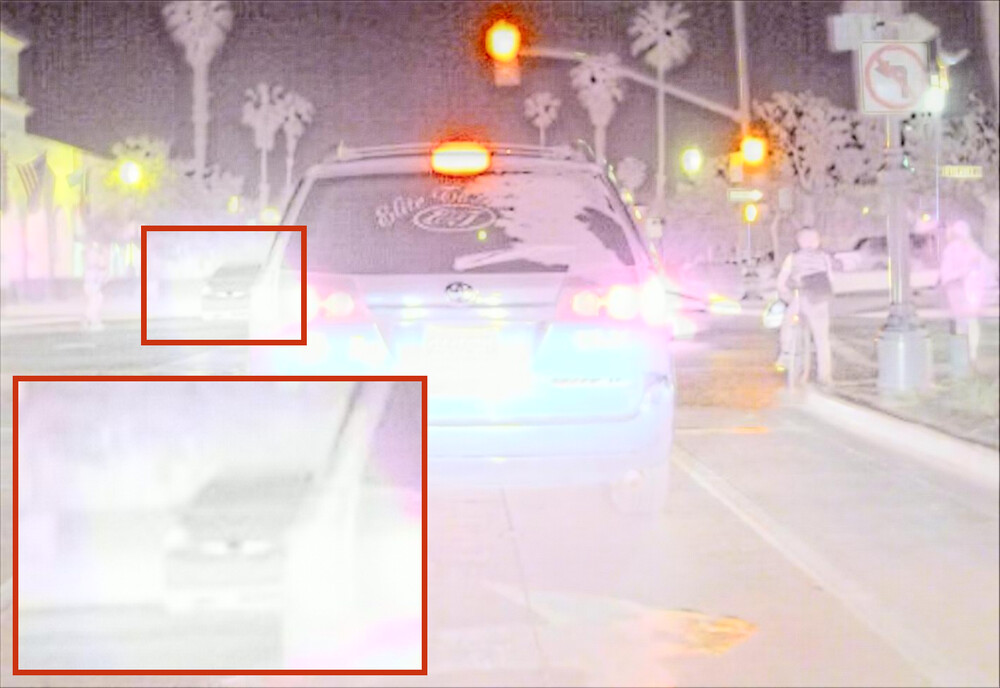} &
\includegraphics[width=0.116\textwidth]{Figures/results/enhancement_comparisons/roadscene_sci_flir_09624/12_sdsfusion_direct_zoom.jpg} &
\includegraphics[width=0.116\textwidth]{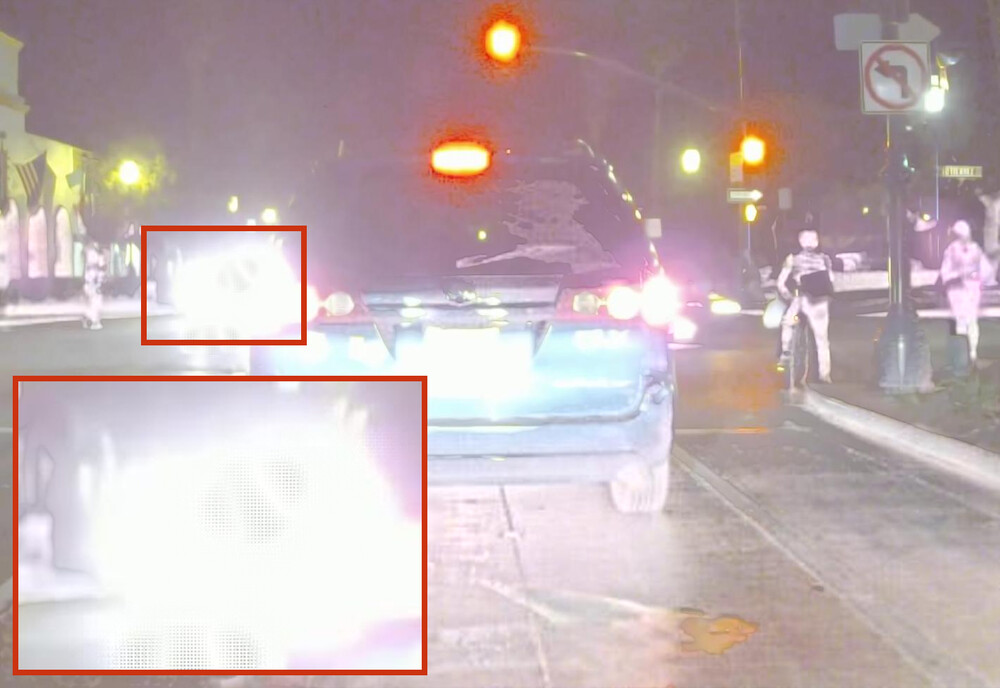} &
\includegraphics[width=0.116\textwidth]{Figures/results/enhancement_comparisons/roadscene_sci_flir_09624/14_ours_direct_zoom.jpg} &
\includegraphics[width=0.116\textwidth]{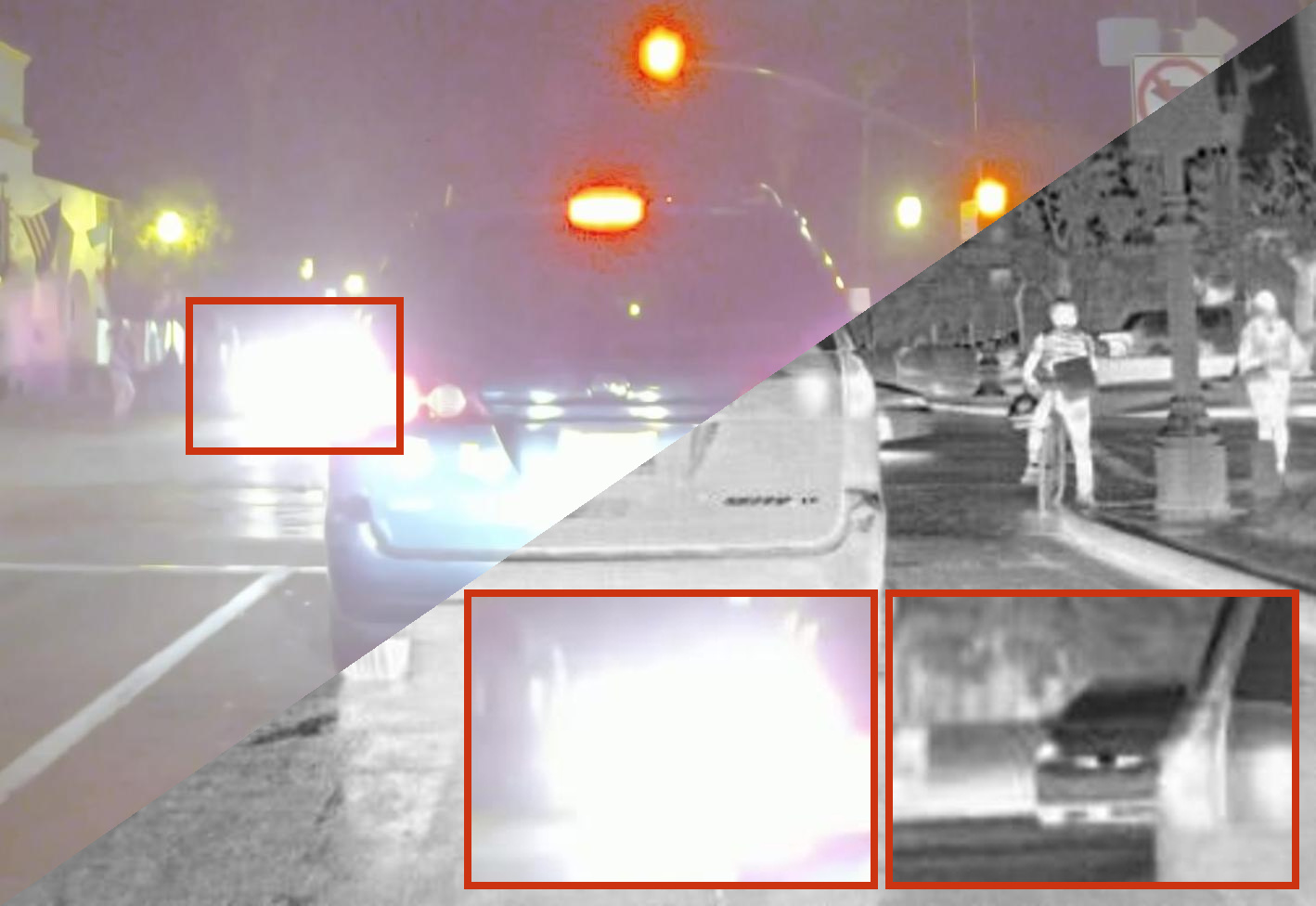} \\
{\small DIVFusion} &
{\small LENFusion} &
{\small DFVO} &
{\small PIVFusion} &
{\small SDSFusion} &
{\small DRFusion} &
{\small Ours} &
{\small VI / IR}
\end{tabular}
\caption{Qualitative comparisons on representative scenes from LLVIP, MSRS, and RoadScene, arranged from top to bottom. Each row presents the paired visible and infrared inputs, six competing methods, and RTEF-Net.}
\label{fig:qualitative_comparison}
\end{figure*}

\subsection{Quantitative Comparisons}

Table~\ref{tab:original_input_comparison} compares RTEF-Net with representative existing methods. RTEF-Net achieves the best overall results on multiple evaluation metrics across LLVIP, MSRS, and RoadScene, demonstrating consistent advantages in texture preservation, exposure reconstruction, and infrared-structure retention. Compared with LENFusion and SDSFusion, RTEF-Net better preserves local details and produces a more balanced luminance distribution, validating the effectiveness of separately modeling texture fusion and exposure refinement. Although it does not rank first in SCD on every dataset, its SCD remains highly competitive.

\subsection{Qualitative Comparisons}

Fig.~\ref{fig:qualitative_comparison} compares representative scenes from LLVIP, MSRS, and RoadScene across the evaluated methods. Although LENFusion achieves the second-best results on several metrics, it does not preserve correspondingly richer texture details. On LLVIP, RTEF-Net retains distant clutter, lane markings, nearby street textures, and pedestrian structures while avoiding the color shifts and dark regions observed in several baselines. On MSRS, it preserves clearer local structures around complex tire textures. On RoadScene, it suppresses saturated visible luminance while retaining distant vehicles in over-exposed regions.

\begin{table}[t]
\centering
\small
\renewcommand{\arraystretch}{1.0}
\setlength{\tabcolsep}{0pt}
\begin{tabular*}{\columnwidth}{@{\extracolsep{\fill}}p{0.13\columnwidth}p{0.18\columnwidth}*{6}{Q{0.115\columnwidth}}@{}}
\toprule
Setting & Method & EN$\uparrow$ & SF$\uparrow$ & SD$\uparrow$ & SCD$\uparrow$ & EME$\uparrow$ & ISGP$\uparrow$ \\
\midrule
Z-DCE & U2Fusion & 6.85 & 12.69 & 31.20 & 1.24 & 4.13 & 0.63 \\
 & LRRNet & 6.77 & 10.00 & 29.80 & 1.03 & 2.79 & 0.94 \\
 & KDFuse & 7.06 & 23.05 & 37.45 & 0.93 & 6.25 & 0.72 \\
 & ReFusion & 7.22 & 10.00 & 40.87 & 1.52 & 4.72 & 0.62 \\
KinD & U2Fusion & 6.90 & 12.15 & 31.89 & 1.24 & 4.20 & 0.63 \\
 & LRRNet & 6.87 & 9.67 & 31.57 & 1.12 & 2.90 & 0.95 \\
 & KDFuse & 7.22 & 22.66 & 40.60 & 1.00 & 6.07 & 0.76 \\
 & ReFusion & 7.22 & 10.25 & 40.31 & 1.45 & 4.81 & 0.60 \\
SCI & U2Fusion & 7.08 & 14.56 & 36.89 & 1.35 & 4.18 & 0.66 \\
 & LRRNet & 7.13 & 14.11 & 39.12 & 1.24 & 3.40 & 0.82 \\
 & KDFuse & 7.43 & 26.44 & 52.15 & 0.94 & 6.17 & 0.82 \\
 & ReFusion & 7.38 & 10.18 & 45.17 & 1.46 & 4.15 & 0.59 \\
Original & DIVFusion & 6.98 & 13.76 & 38.04 & 1.30 & 3.03 & 0.93 \\
 & LENFusion & \underline{7.60} & \underline{32.87} & \underline{54.56} & 1.31 & \underline{9.29} & \underline{1.07} \\
 & DFVO & 7.22 & 24.74 & 47.17 & 0.99 & 7.03 & 0.89 \\
 & PIVFusion & 7.25 & 16.07 & 47.58 & \textbf{1.70} & 7.03 & 0.81 \\
 & SDSFusion & 7.33 & 19.36 & 48.11 & 1.51 & 5.24 & 0.96 \\
 & DRFusion & 7.36 & 22.18 & 48.25 & 1.48 & 6.73 & 0.99 \\
 & Ours & \textbf{7.69} & \textbf{34.70} & \textbf{61.43} & \underline{1.51} & \textbf{14.50} & \textbf{1.52} \\
\bottomrule
\end{tabular*}
\caption{Fusion metrics on the LLVIP dataset. Zero-DCE, KinD, and SCI enhance VI before fusion with unchanged IR, while Original uses the unenhanced VI--IR inputs.}
\label{tab:setting_llvip}
\end{table}

\begin{figure}[t]
\centering
\setlength{\tabcolsep}{0.6mm}
\begin{tabular}{@{}cccc@{}}
\includegraphics[width=0.238\columnwidth]{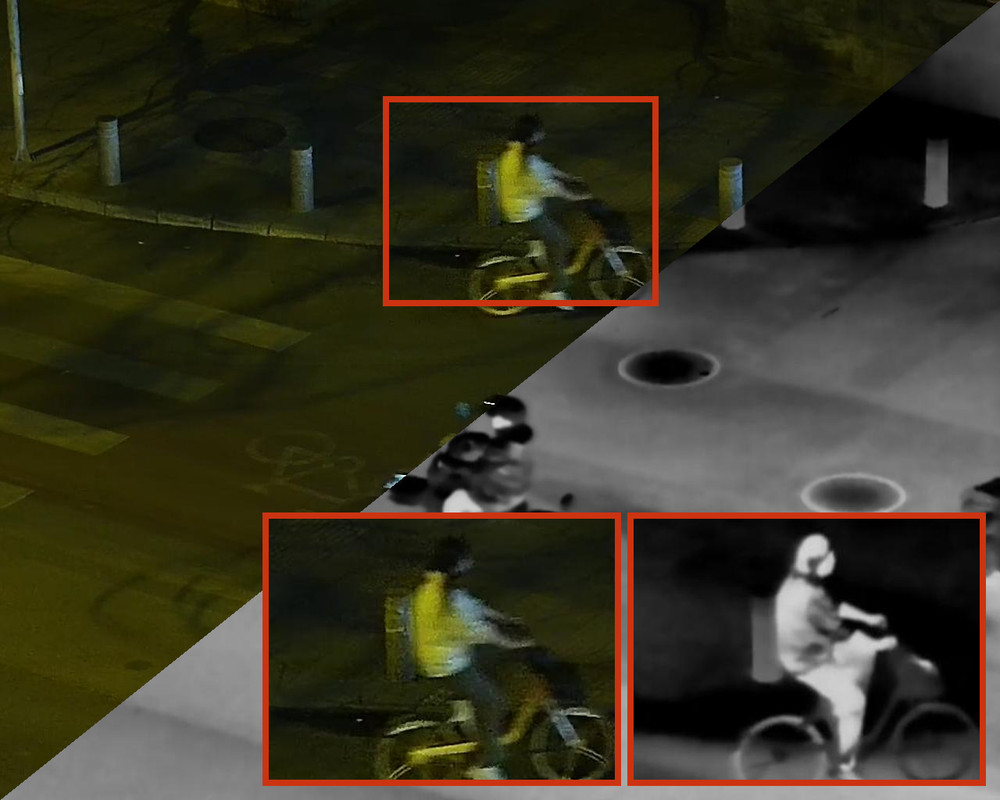} &
\includegraphics[width=0.238\columnwidth]{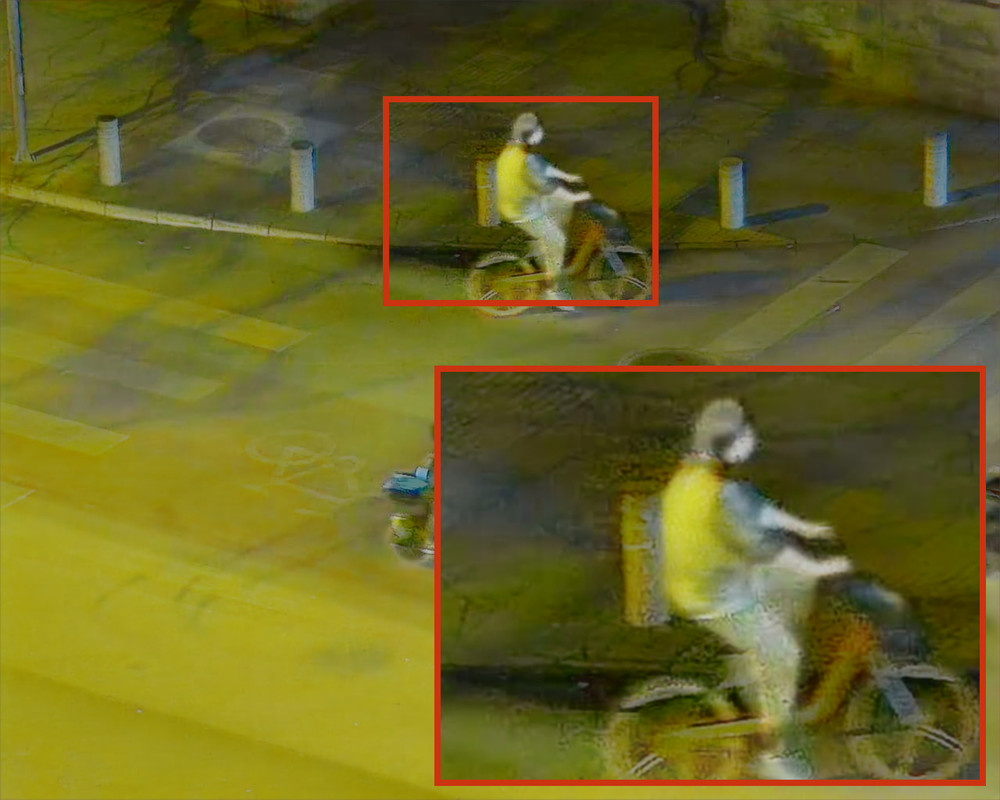} &
\includegraphics[width=0.238\columnwidth]{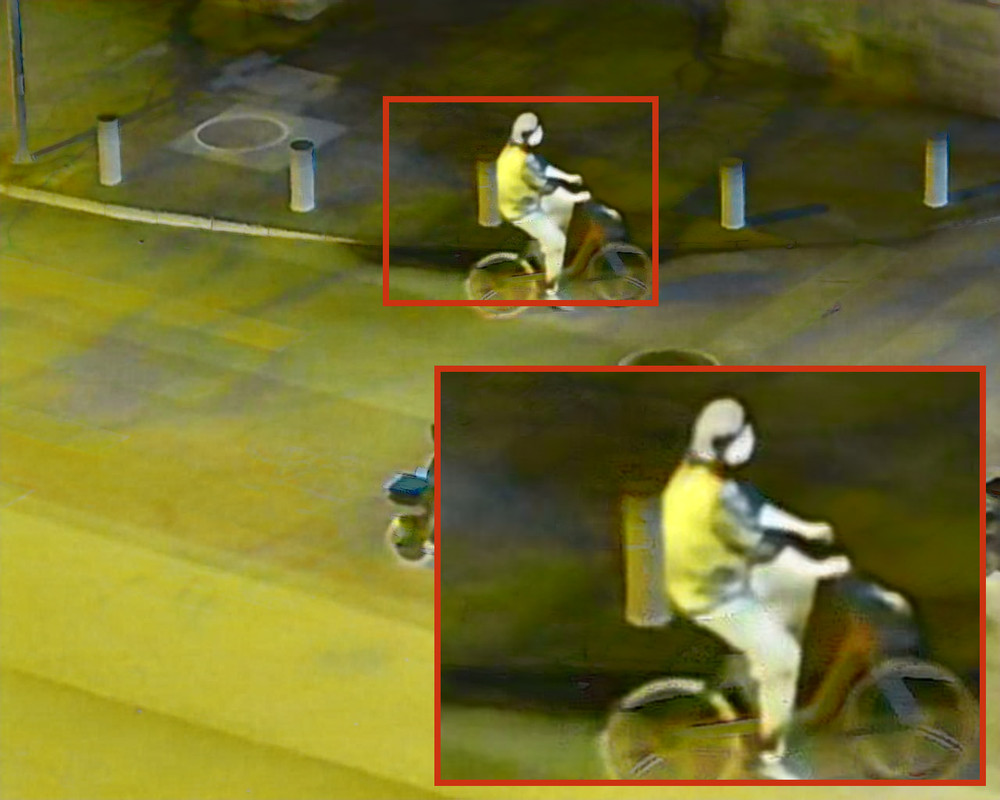} &
\includegraphics[width=0.238\columnwidth]{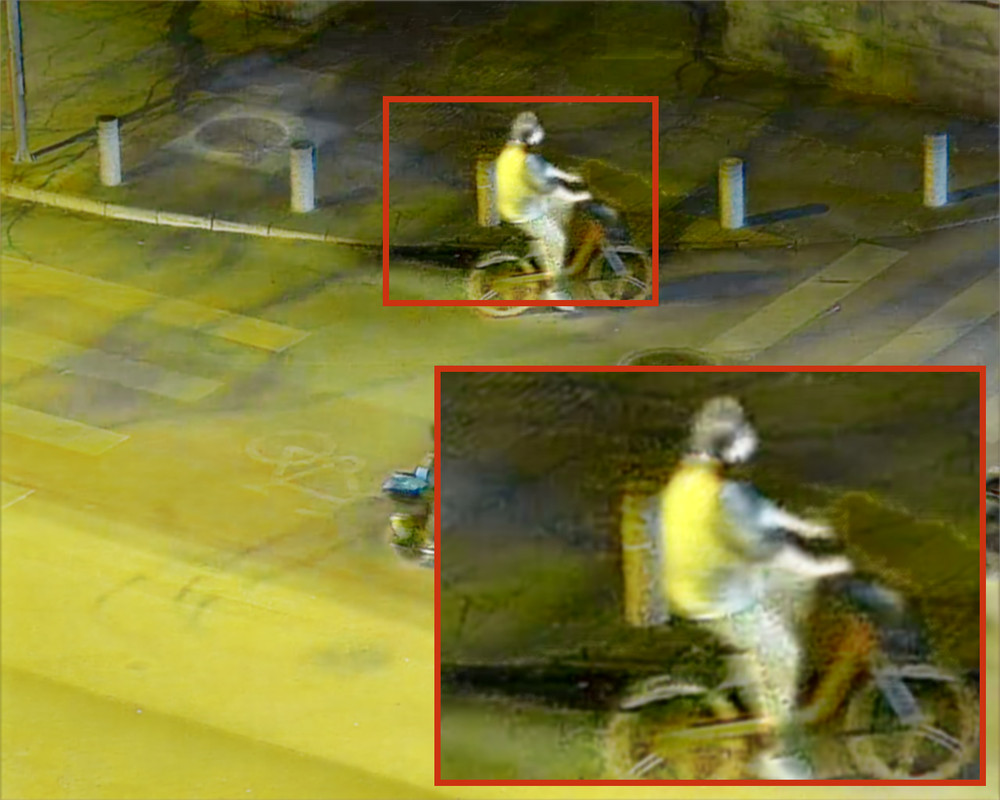} \\
{\small VI / IR} &
{\small U2Fusion} &
{\small LRRNet} &
{\small ReFusion} \\[0.6mm]
\includegraphics[width=0.238\columnwidth]{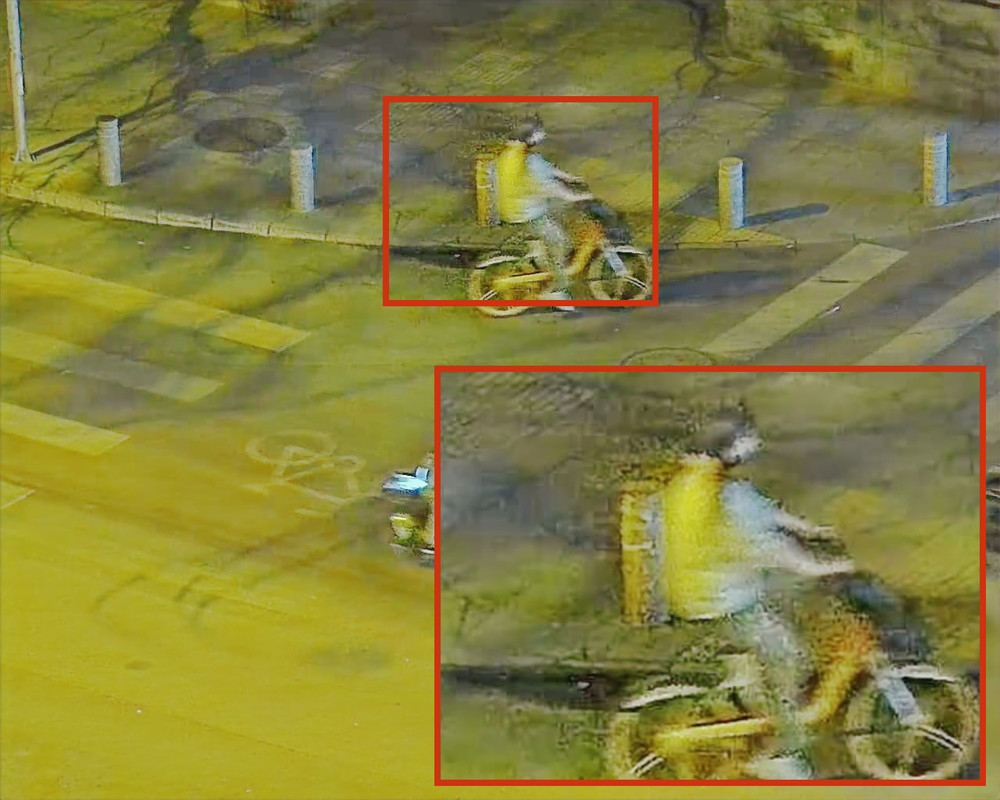} &
\includegraphics[width=0.238\columnwidth]{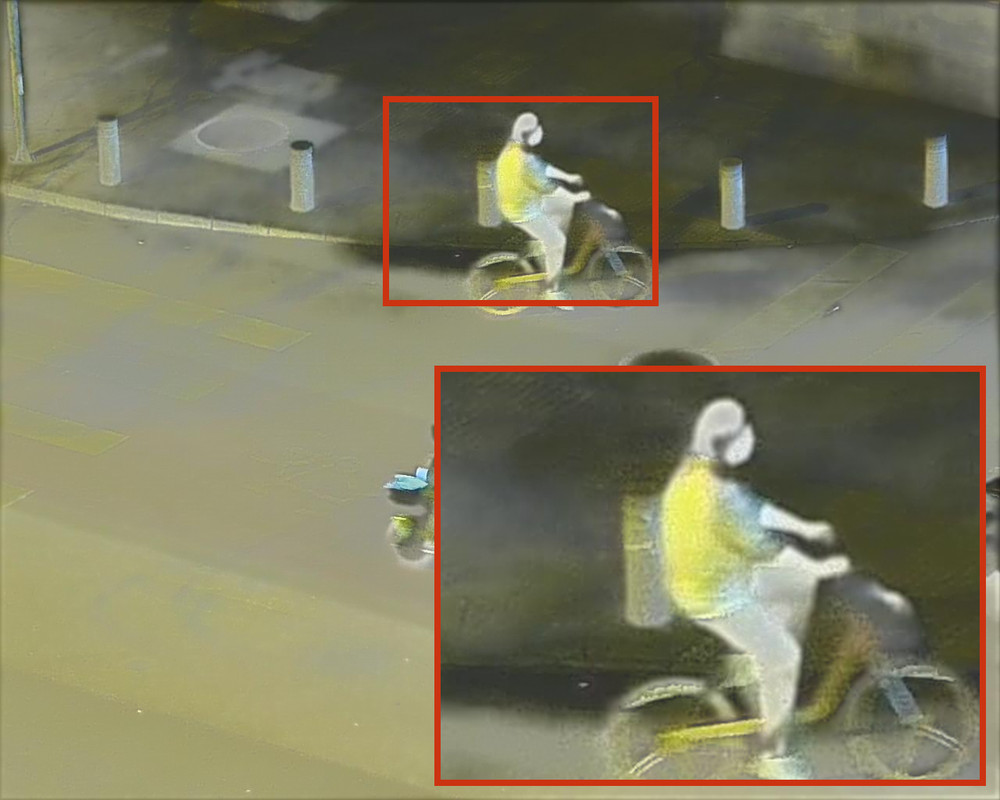} &
\includegraphics[width=0.238\columnwidth]{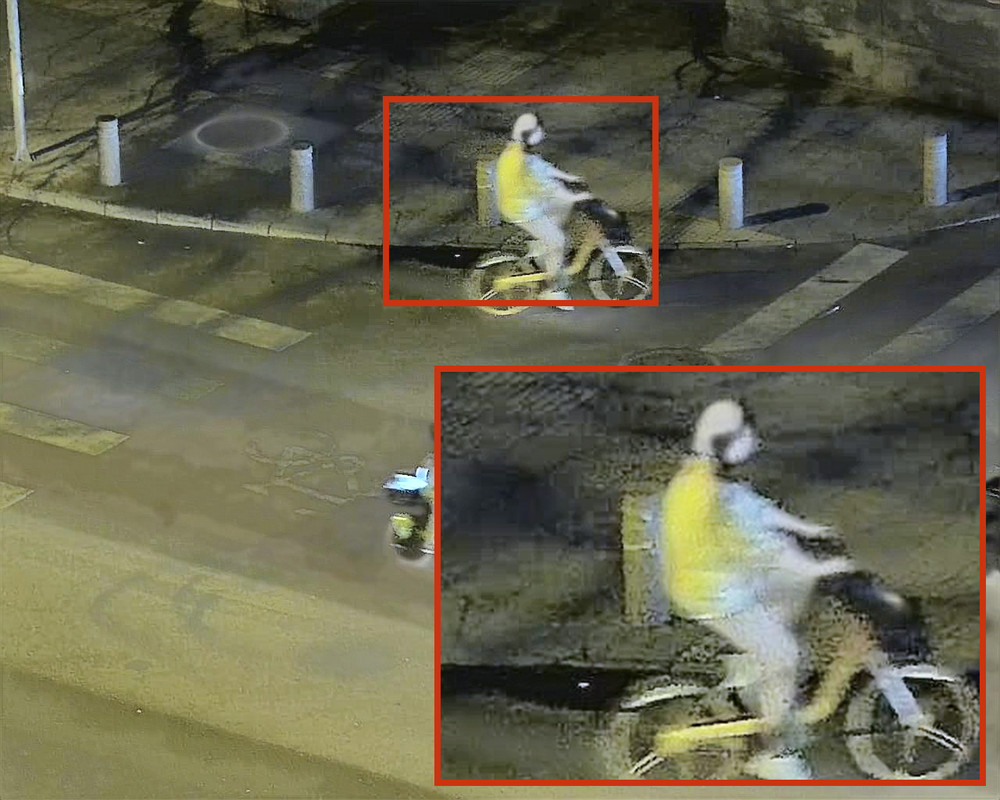} &
\includegraphics[width=0.238\columnwidth]{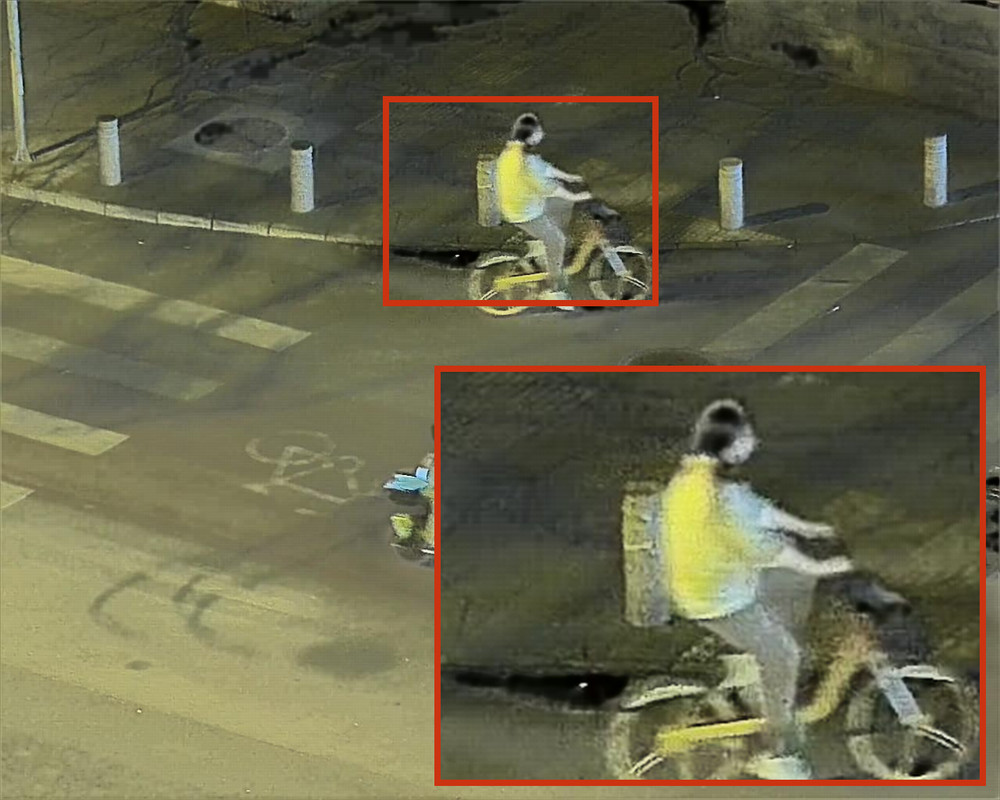} \\
{\small KDFuse} &
{\small DIVFusion} &
{\small LENFusion} &
{\small DFVO} \\[0.6mm]
\includegraphics[width=0.238\columnwidth]{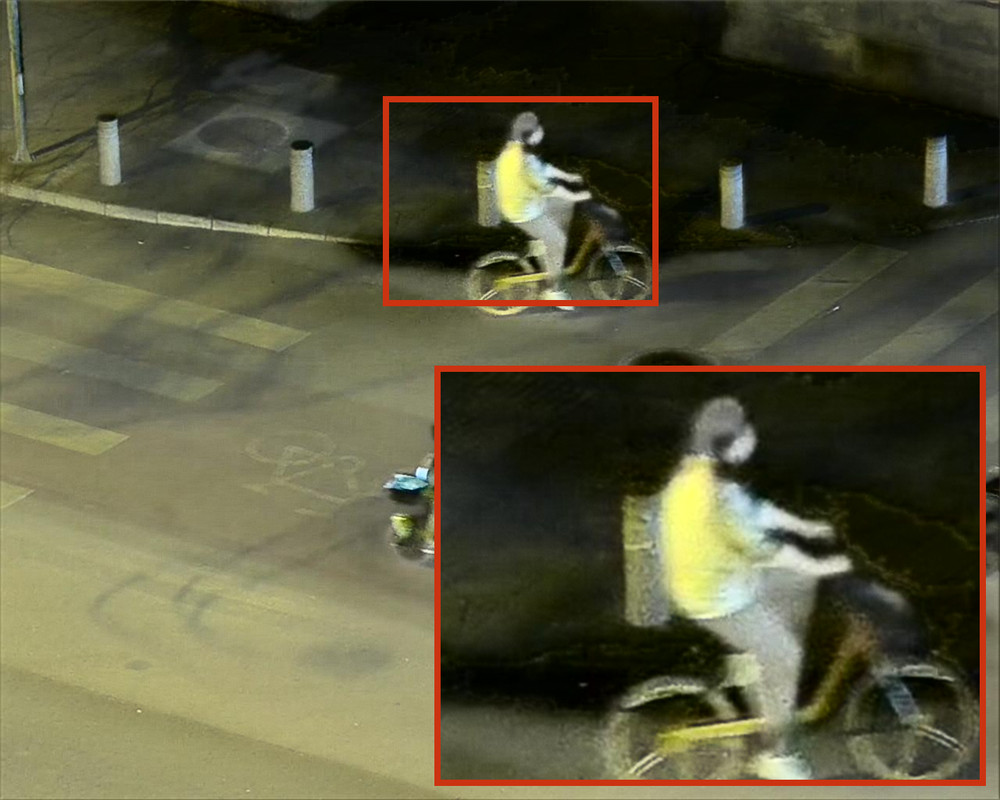} &
\includegraphics[width=0.238\columnwidth]{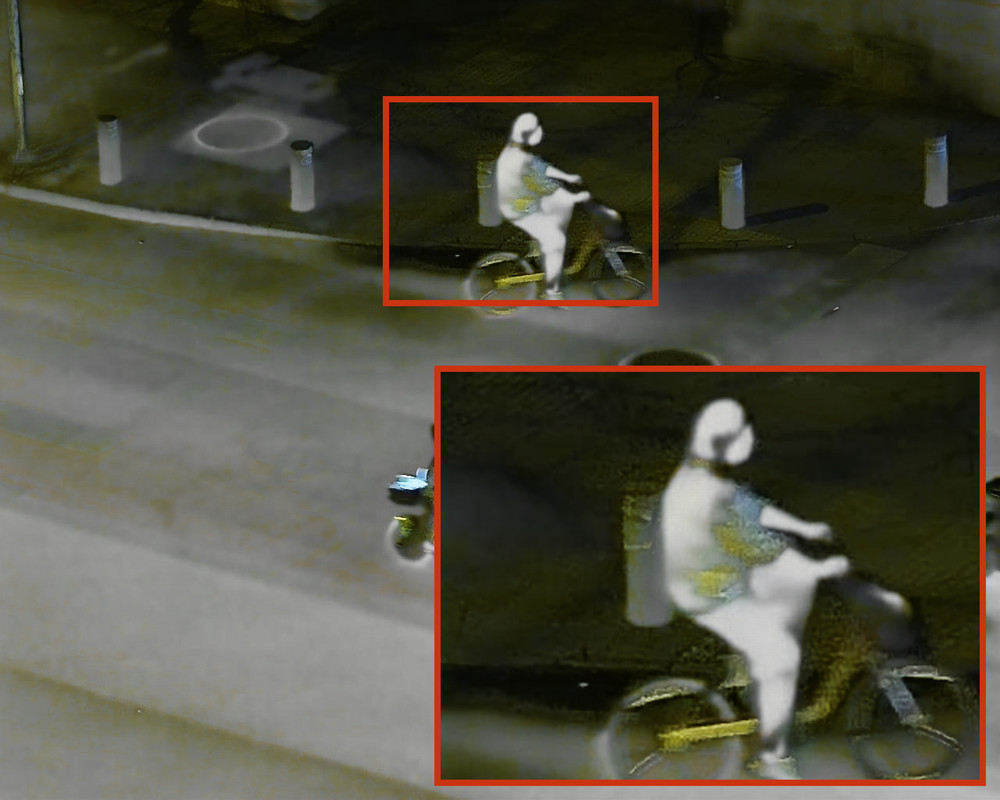} &
\includegraphics[width=0.238\columnwidth]{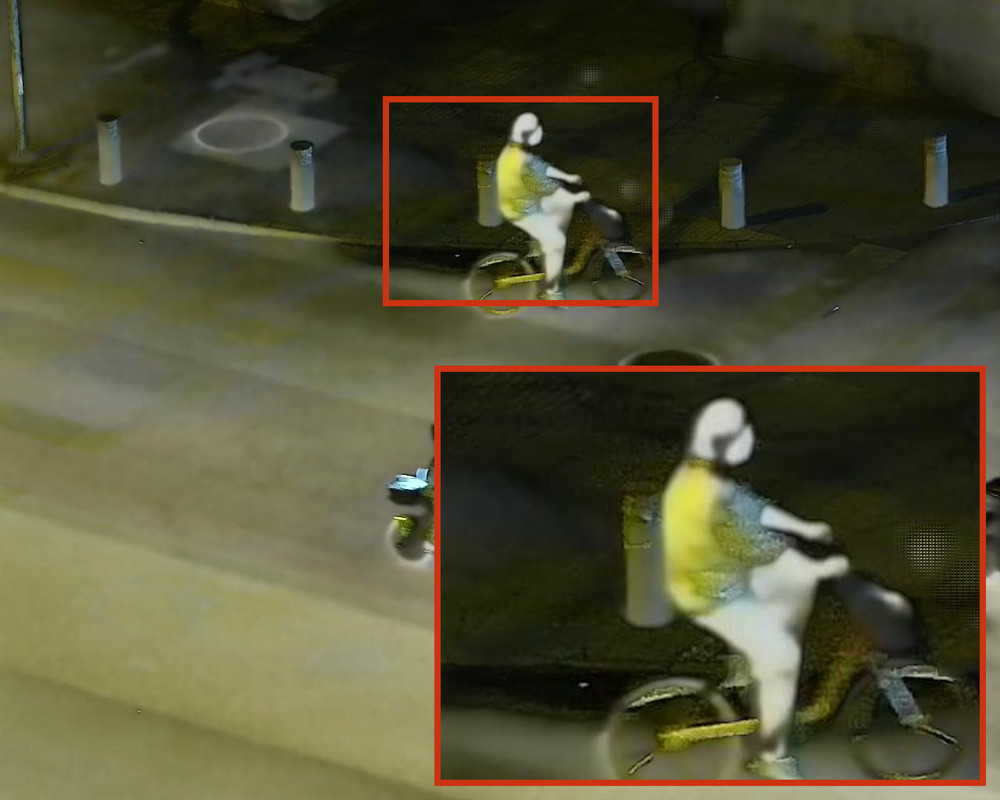} &
\includegraphics[width=0.238\columnwidth]{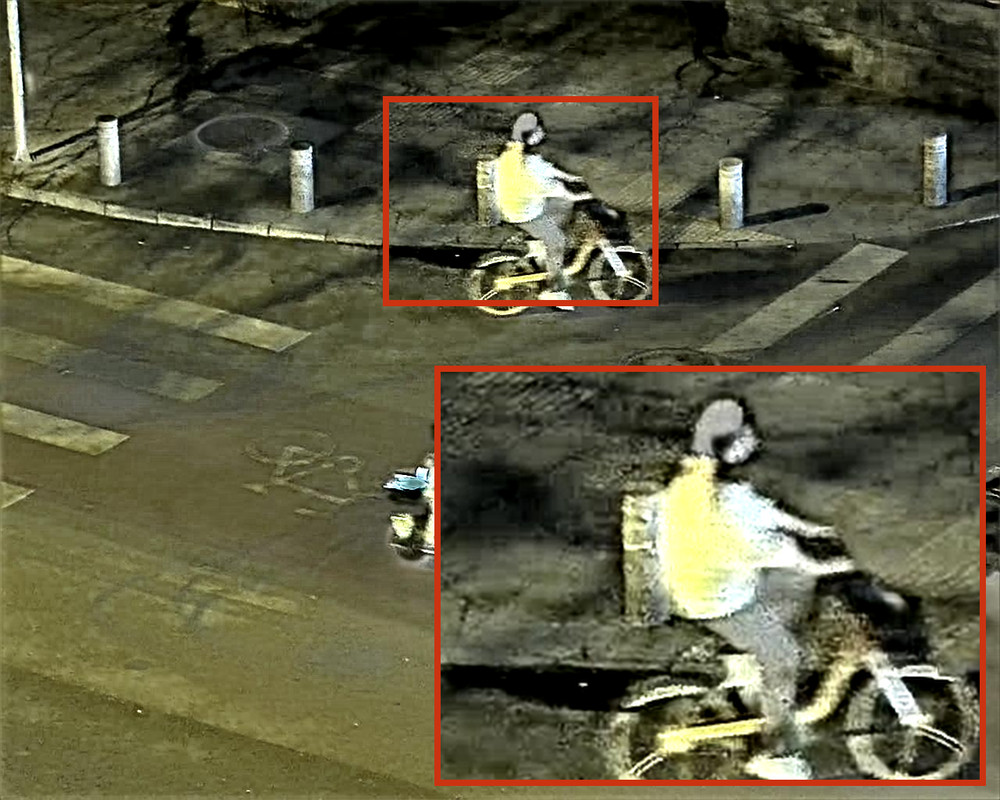} \\
{\small PIVFusion} &
{\small SDSFusion} &
{\small DRFusion} &
{\small Ours}
\end{tabular}
\caption{LLVIP scene showing the enhancement–fusion results of U2Fusion, LRRNet, KDFuse, and ReFusion with KinD preprocessing.}
\label{fig:enhancement_assisted_llvip}
\end{figure}

\subsection{Enhancement-Assisted LLVIP Comparison}

We compare RTEF-Net with four VIF methods, including U2Fusion~\citep{xu2022u2fusion}, LRRNet~\citep{li2023lrrnet}, KDFuse~\citep{yang2025kdfuse}, and ReFusion~\citep{bai2025refusion}. Their VI inputs are enhanced by Zero-DCE~\citep{guo2020zero}, KinD~\citep{zhang2019kind}, or SCI~\citep{ma2022sci}, while the IR inputs remain unchanged. Enhancement improves results, but the gains vary across methods. RTEF-Net directly uses the original VI/IR inputs and achieves the best EN, SF, SD, EME, and ISGP scores on LLVIP. Fig.~\ref{fig:enhancement_assisted_llvip} shows the results on an LLVIP scene. KinD increases visible brightness, but the fused results still differ in texture, exposure, and target contrast. RTEF-Net preserves the cyclist and road details with more balanced exposure.

\begin{table}[t]
\centering
\small
\setlength{\tabcolsep}{0pt}
\begin{tabular*}{\columnwidth}{
  @{\extracolsep{\fill}}
  >{\raggedright\arraybackslash}p{0.28\columnwidth}
  *{6}{Q{0.12\columnwidth}}
  @{}
}
\toprule
Variant
& EN$\uparrow$& SF$\uparrow$& SD$\uparrow$& SCD$\uparrow$& EME$\uparrow$& ISGP$\uparrow$ \\
\midrule
w/o IGVRD& 7.428& 16.693& 53.350& 1.541& 6.513& 1.452 \\
w/o Intra& 7.481& 19.875& 55.994& 1.451& 8.480& 1.337 \\
w/o Inter& 7.427& 19.447& 53.251& \underline{1.558}& 7.557& 1.274 \\
w/o DPEM& 7.423& 17.231& 53.665& \textbf{1.562}& 6.056& 1.240 \\
\midrule
One Cycle& 7.418& 17.517& 52.727& 1.530& 6.456& 1.116 \\
Two Cycles& 7.504& 19.117& 54.153& 1.495& 7.062& 1.311 \\
\midrule
Shared Cell& 7.453& 19.435& 54.755& 1.500& \textbf{8.945}& 1.379 \\
IR$\rightarrow$VI Only& \underline{7.514}& 19.840& \underline{56.199}& 1.516& 8.033& \textbf{1.559} \\
Single Exp.& 7.507& \underline{19.958}& 54.808& 1.487& 8.435& \underline{1.497} \\
\midrule
Full& \textbf{7.524}& \textbf{20.204}& \textbf{56.673}& 1.529& \underline{8.894}& 1.464 \\
\bottomrule
\end{tabular*}
\caption{Ablation results averaged over 150 image pairs, with 50 from each of LLVIP, MSRS, and RoadScene.}
\label{tab:ablation}
\end{table}

\subsection{Ablation Study}
Table~\ref{tab:ablation} reports the average results over 150 image pairs, with 50 pairs from each of LLVIP, MSRS, and RoadScene.

\noindent\textbf{Network Design.}
Removing IGVRD, either of the texture-enhancement blocks, or Detail-Preserving Exposure Modulation (DPEM) degrades the overall fusion performance, confirming their complementary roles. The texture-related modules improve structural extraction and cross-modal integration under luminance degradation, while DPEM supports exposure reconstruction with detail preservation. Although removing DPEM increases SCD, it leads to weaker overall performance.

\noindent\textbf{Recurrence Depth.}
Increasing the number of cycles from one to three progressively improves performance, showing that recurrent refinement facilitates both structural integration and exposure reconstruction. Accordingly, the three-cycle configuration is adopted in the full model.

\noindent\textbf{Recurrent Design Choices.}
Parameter sharing achieves local-contrast performance but is less balanced than using non-shared cells. IR$\rightarrow$VI-only transfer emphasizes infrared-edge preservation, whereas bidirectional transfer integrates complementary structures from both modalities. Likewise, updating exposure only in the final cell is less effective than recurrent exposure refinement. Overall, the Full model provides the best balance, validating the use of non-shared cells, bidirectional texture transfer, and iterative exposure updates.

\subsection{Discussion}
\begin{figure}[t]
\centering
\setlength{\tabcolsep}{0.4mm}
\begin{tabular}{@{}*{5}{c}@{}}
\includegraphics[width=0.19\columnwidth]{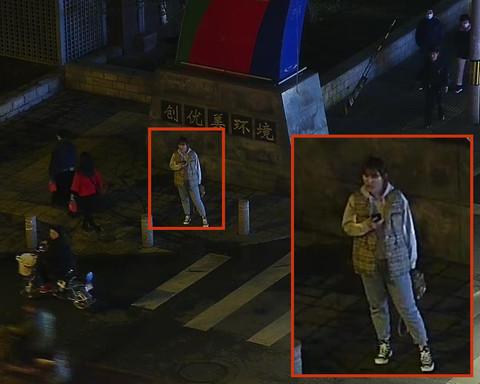} &
\includegraphics[width=0.19\columnwidth]{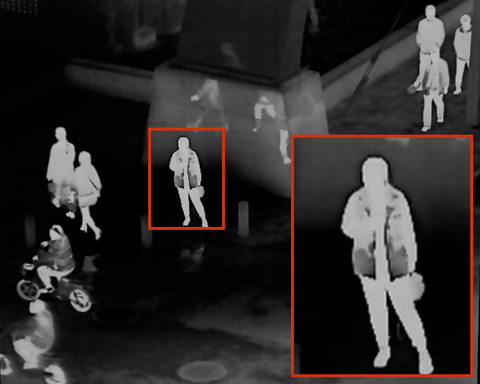} &
\includegraphics[width=0.19\columnwidth]{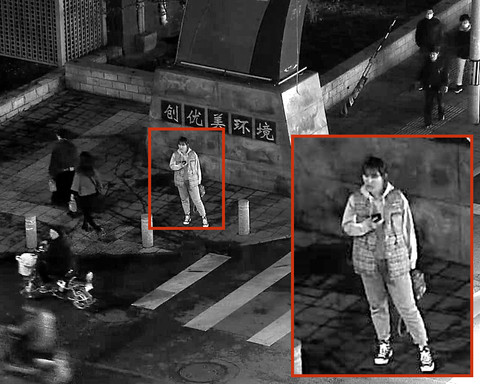} &
\includegraphics[width=0.19\columnwidth]{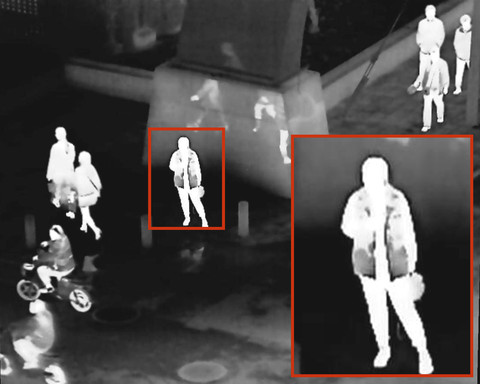} &
\includegraphics[width=0.19\columnwidth]{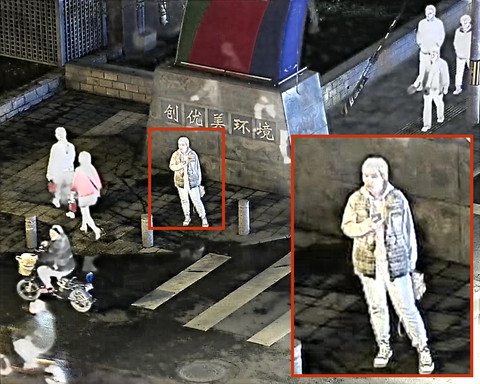} \\
{\small Visible} &
{\small Infrared} &
{\small VI target} &
{\small IR target} &
{\small Fusion} \\[0.6mm]
\includegraphics[width=0.19\columnwidth]{Figures/results/exposure_flexibility/llvip_010451/01_visible_zoom.jpg} &
\includegraphics[width=0.19\columnwidth]{Figures/results/exposure_flexibility/llvip_010451/02_infrared_zoom.jpg} &
\includegraphics[width=0.19\columnwidth]{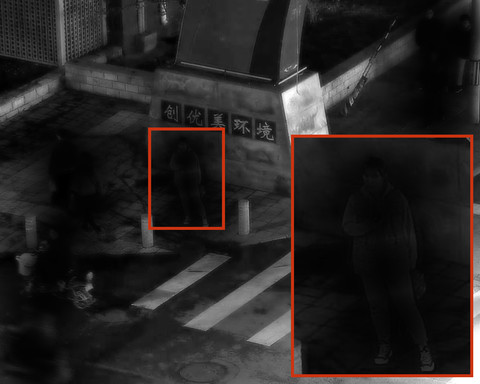} &
\includegraphics[width=0.19\columnwidth]{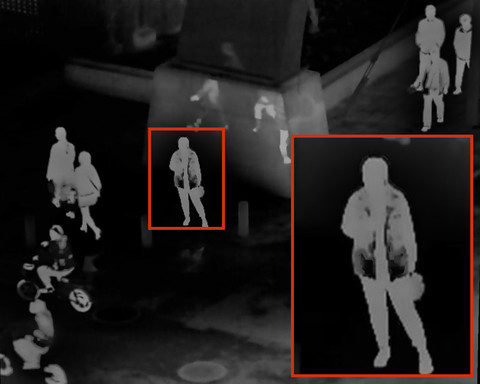} &
\includegraphics[width=0.19\columnwidth]{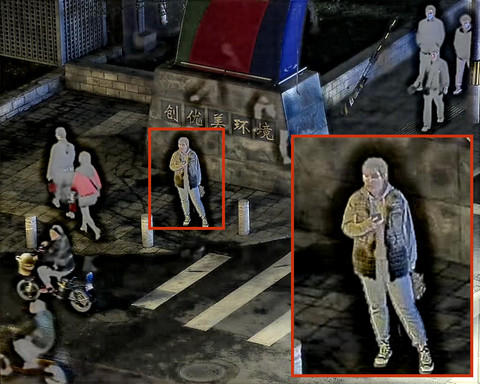} \\
{\small Visible} &
{\small Infrared} &
{\small VI target} &
{\small IR target} &
{\small Fusion}
\end{tabular}
\caption{Exposure-target flexibility on LLVIP. The third and fourth columns visualize the targets. RTEF-Net (top) and the exposure-target variant (bottom) share the same architecture but are trained with different target supervision.}
\label{fig:exposure_flexibility}
\end{figure}

\noindent\textbf{Exposure Flexibility.}
With the network architecture fixed, fused-image exposure can be adjusted by changing only the exposure targets. As shown in Fig.~\ref{fig:exposure_flexibility}, both the visible-derived target $\mathbf{Y}_{v}^{\star}$ and the infrared-derived target $\mathbf{Y}_{i}^{\star}$ reduce luminance around salient infrared targets, while $\mathbf{Y}_{i}^{\star}$ preserves the brightness of the target cores. Their joint guidance produces a complex, spatially varying exposure distribution that suppresses the target surroundings while preserving salient responses, thereby enhancing target-to-background contrast and emphasizing infrared-salient structures.

\begin{table}[t]
\centering
\small
\renewcommand{\arraystretch}{1.0}
\setlength{\tabcolsep}{0pt}
\begin{tabular*}{\columnwidth}{@{\extracolsep{\fill}}p{0.25\columnwidth}Q{0.15\columnwidth}Q{0.18\columnwidth}Q{0.24\columnwidth}Q{0.18\columnwidth}@{}}
\toprule
Method & AP$_{50}\uparrow$ & AP$_{50:95}\uparrow$ & R@0.1 FPPI$\uparrow$ & LAMR$\downarrow$ \\
\midrule
Visible & 0.7795 & 0.4001 & 0.6849 & 0.3352 \\
Infrared & 0.8660 & 0.5043 & 0.8288 & 0.2466 \\
\midrule
U2Fusion & 0.8571 & 0.4961 & 0.7808 & 0.2389 \\
DIVFusion & 0.8523 & 0.4970 & \underline{0.8288} & 0.2552 \\
LRRNet & \underline{0.8694} & \underline{0.5029} & 0.8151 & 0.2514 \\
LENFusion & 0.8114 & 0.4500 & 0.7671 & 0.3063 \\
DFVO & 0.8065 & 0.4286 & 0.7260 & 0.3259 \\
KDFuse & 0.8623 & 0.4945 & \underline{0.8288} & \underline{0.2358} \\
PIVFusion & 0.8369 & 0.4640 & 0.7808 & 0.2544 \\
ReFusion & 0.8421 & 0.4853 & 0.7740 & 0.2870 \\
SDSFusion & 0.8474 & 0.4923 & 0.7877 & 0.2818 \\
DRFusion & 0.8649 & 0.5001 & 0.8014 & 0.2712 \\
Ours & \textbf{0.8832} & \textbf{0.5060} & \textbf{0.8493} & \textbf{0.2003} \\
\bottomrule
\end{tabular*}
\caption{Quantitative results of YOLOv5l-based downstream pedestrian detection on LLVIP.}
\label{tab:pedestrian_detection}
\end{table}

\noindent\textbf{Downstream Detection.}
We evaluate the downstream pedestrian-detection performance of RTEF-Net. In this experiment, our fusion results are generated using the exposure-control strategy described in the preceding Exposure Flexibility section. Person-only YOLOv5l detectors~\citep{jocher2020yolov5} are fine-tuned using visible images, infrared images, ten baseline fusion results, and our fusion results. The training set contains 250 images from each input domain, while the scene-disjoint test set contains 50 images from each domain. All domains follow the same detector configuration and evaluation protocol. As shown in Table~\ref{tab:pedestrian_detection}, RTEF-Net achieves the best performance among the compared fusion methods on all four retained metrics. This result indicates that the model preserves useful pedestrian cues while supporting flexible exposure adjustment.

\section{Conclusion}
RTEF-Net uses two stages to separate structural fusion from exposure reconstruction for low-light visible-infrared fusion. Infrared-Guided Visible Retinex Decomposition reduces degraded visible illumination through infrared structural guidance. Recurrent Texture Fusion and Exposure Refinement enhances modality-specific details, transfers structures bidirectionally, and iteratively updates an exposure map. Detail-Preserving Exposure Modulation applies the map to the low-frequency base before restoring residual details, enabling spatially adaptive exposure reconstruction while preserving high-frequency structures. Experiments on three datasets demonstrate fusion performance, while multi-seed ablations validate the main components and recurrent design. Exposure-target variants demonstrate flexible exposure control, while downstream results confirm useful cues for nighttime pedestrian detection. Overall, coordinated yet decoupled texture and exposure processing provides an effective solution for low-light visible-infrared fusion.

\bibliography{rtefnet_references}

\end{document}